\documentclass[10pt,twocolumn,letterpaper]{article}

\usepackage[pagenumbers]{cvpr} % To force page numbers, e.g. for an arXiv version

\usepackage{multirow}
\usepackage{cuted}
\usepackage{caption}
\usepackage{makecell}
\usepackage{placeins}
\usepackage{booktabs}
\usepackage{threeparttable}
\usepackage{bibunits}
\usepackage{etoolbox}
\definecolor{cvprblue}{rgb}{0.21,0.49,0.74}
\usepackage[breaklinks,colorlinks,allcolors=cvprblue]{hyperref}

\def\confName{CVPR}
\def\confYear{2027}

\makeatletter
\patchcmd{\@maketitle}{\vskip .375in}{\vskip 0in}{}{}
\makeatletter
\patchcmd{\abstract}
    {\vspace*{12pt}}
    {\vspace*{3pt}}
    {}{}
\makeatother

\title{From Symbols to Scenes: Navigation Policy Transfer Across \\Extreme Visual Gaps}
\author{Lingyu Zhang\qquad Boyuan Chen\\
Duke University\\
\small\url{https://generalroboticslab.com/ExtremeTransfer}}

\begin{document}
\maketitle

\begin{strip}
    \vspace{-40pt}
    \centering
    \includegraphics[width=\textwidth]{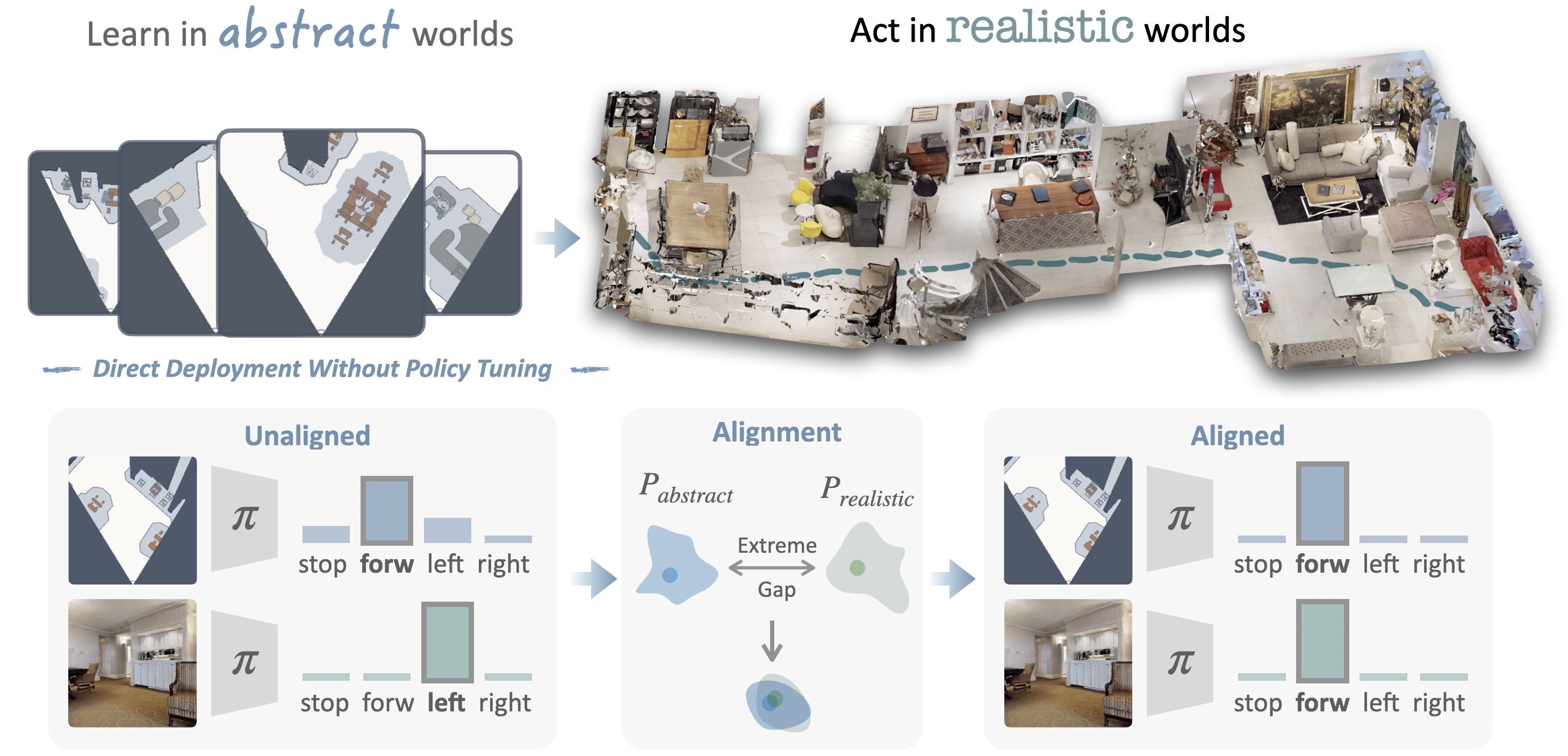}
    \captionsetup{hypcap=false}
    \captionof{figure}{\textbf{Learn in abstract worlds, act in realistic worlds.} We propose a framework to transfer visual policies trained in low-fidelity abstract environments to photorealistic environments without additional policy training. The policies learn semantic navigation behavior from simple geometry and symbolic observations without high-fidelity rendering. We introduce a visual representation alignment method to align observations across extreme visual gaps, allowing policies trained on symbolic maps to act on realistic first-person observations.}
    \captionsetup{hypcap=true}
    \label{fig: teaser}
\end{strip}

\begin{abstract}
Training visual navigation policies typically requires realistic 3D environments that are costly to construct and simulate. Yet much of the behavior needed for navigation can be learned from simpler representations of spatial structure and object semantics. We investigate whether policies trained entirely in abstract environments can transfer to photorealistic scenes. Our approach trains navigation policies in procedurally generated 2D environments represented by simple geometry and symbolic objects. To bridge the visual gap, we constructed abstract correspondence of realistic observations, forming pairs to align frozen vision foundation model features through regularized canonical correlation analysis. The resulting shared representation enables direct policy transfer by switching domain-specific linear projections, without additional policy optimization in the target environment. Our approach achieves zero-shot success rates of 90.4\% on HM3Dv1 PointNav, 52.6\% on HM3Dv1 ObjectNav, and 58.0\% on HM3Dv2 ObjectNav. The abstract simulator also achieves 44\% higher stepping throughput while using 6.8\% of the CPU memory required by Habitat. These results demonstrate that navigation policies can learn transferable behavior from highly simplified environments when their visual representations are aligned across extreme visual gaps.
\end{abstract}  
\vspace{-10pt}
\section{Introduction}
\label{sec:intro}

Training visual navigation policies often relies on realistic 3D environments that approximate the visual appearance of deployment scenes \cite{alghonaim2021benchmarking}. However, constructing these environments requires substantial effort in data collection, asset creation, and graphics engineering \cite{shah2017airsim, muller2018sim4cv, habitat, gong2023arnold, dosovitskiy2017carla, galazka2021cithrus2, shen2021igibson, li2023behavior, yang2023unisim}. Collecting and annotating realistic scene datasets can demand hundreds to thousands of human hours \cite{hm3d, hm3dsem}, while high-fidelity rendering adds computational overhead to large-scale policy training \cite{habitat, berges2023galactic}. These costs motivate learning transferable policies with less visual realism.

\begin{figure}[t]
  \centering
   \includegraphics[width=\linewidth]{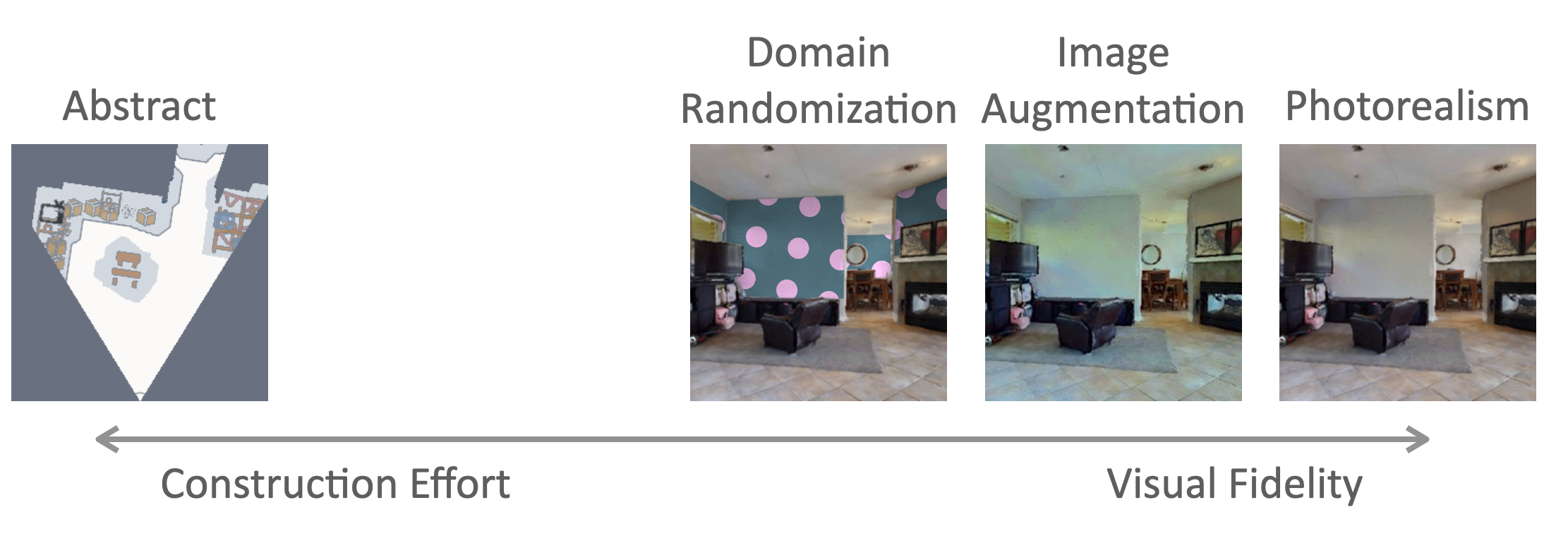}
   \caption{Common policy generalization methods still preserve high visual similarity to the target domain. We study transfer from highly abstract symbolic observations to photorealistic environments.}
   \label{fig: fidelity}
   \vspace{-15pt}
\end{figure}

\begin{figure*}[t]
  \centering
   \includegraphics[width=\linewidth]{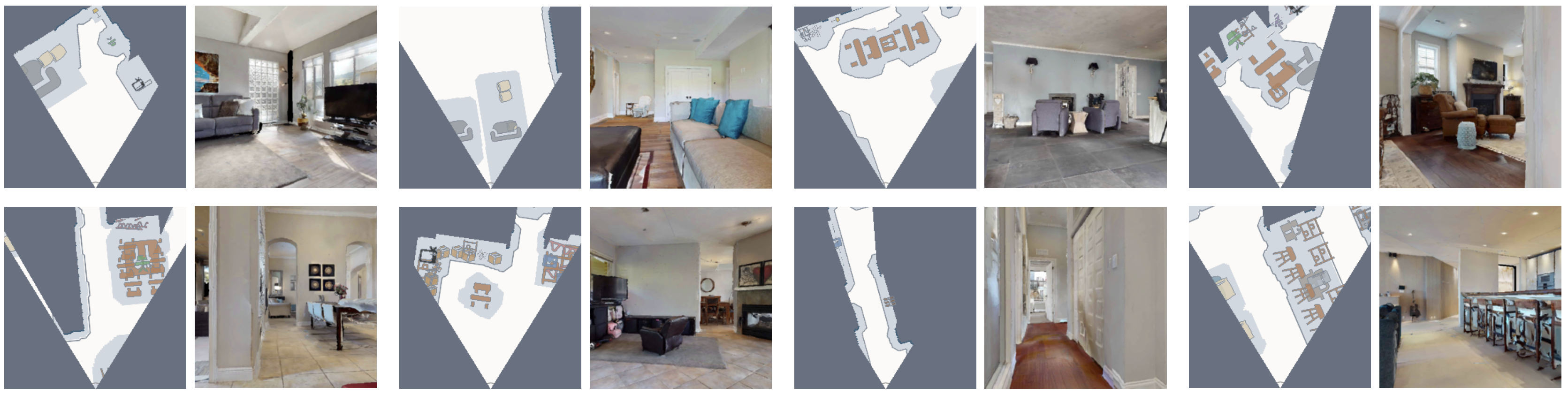}
   \caption{\textbf{Corresponding observations across extreme fidelity gaps.} Source observations use symbolic maps for navigation. Target observations use first-person RGB in scanned indoor scenes.}
   \vspace{-8pt}
   \label{fig: examples}
\end{figure*}

Existing approaches improve visual generalization through domain randomization \cite{sadeghi2016cad2rl,andrychowicz2020learning} and data augmentation \cite{laskin2020curl,yarats2021image}, varying appearance through textures, colors, and lighting. These methods typically still require high-fidelity 3D scenes with recognizable object shapes that share structural similarity with the target domain. We study a more extreme setting where visual realism is reduced to a minimum in exchange for fast, procedurally generated experience (\cref{fig: fidelity}). Our insight is that many navigation behaviors depend on spatial structure and object relationships that can be represented with simple geometry and symbols. Inspired by how humans navigate unfamiliar environments using simple hand-drawn maps, we explore whether embodied agents can learn transferable policies from similarly abstract representations. We therefore train policies in procedurally generated 2D environments with symbolic objects and traversability maps, eliminating the need for realistic rendering during policy learning (\cref{fig: examples}).

Transferring these policies to realistic environments presents a substantial visual gap. Although corresponding observations differ dramatically in pixel space, they may share task-relevant information in the feature space of pretrained vision foundation models (VFMs). Models such as CLIP, SigLIP, and DINO learn generalizable visual representations from large-scale datasets \cite{clip,tschannen2025siglip2,dinov3}. We hypothesize that their features can reduce extreme visual differences to a simpler representation alignment problem, enabling policies to operate across domains without retraining. 

Building on this hypothesis, we introduce a framework for zero-shot navigation policy transfer from abstract to photorealistic environments. We first construct limited paired observations by rendering symbolic counterparts of states recorded in the target environment. Using a frozen VFM, we apply regularized Canonical Correlation Analysis (CCA) \cite{cca} to learn domain-specific linear projections into a shared feature space. This alignment is computed in closed form without gradient-based optimization. We then train a reinforcement learning policy entirely in the low-fidelity environment using the aligned source features. At deployment, the policy operates directly on photorealistic observations by switching to the target-domain projection, without additional policy training or parameter updates.

We evaluate our approach on PointNav and ObjectNav in Habitat \cite{habitat,hm3d,hm3dsem}. Navigation policies trained entirely on 2D symbolic observations achieve zero-shot success rates of 90.4\% on HM3Dv1 PointNav, 52.6\% on HM3Dv1 ObjectNav, and 58.0\% on HM3Dv2 ObjectNav. Our analyses show that alignment increases cross-fidelity action agreement from 43.3\% to 83.5\%, and that source semantic context, procedural generation diversity, and spatial visual features all contribute to transfer. Our low-fidelity simulator also achieves 44\% higher stepping throughput while using only 6.8\% of Habitat's CPU memory. Our results demonstrate that navigation policies can learn transferable behavior in highly abstract environments, reducing their dependence on photorealistic training.

\section{Related Work}
\vspace{-2pt}
\label{sec: related_work}
\subsection{Visual Policy Transfer}
Domain randomization \cite{sadeghi2016cad2rl, andrychowicz2020learning} and visual augmentation \cite{laskin2020curl, yarats2021image} improve policy generalization by increasing appearance diversity during training. Natural language has also been explored as an intermediate representation for sim-to-real transfer \cite{language_sim2real}. These approaches generally preserve recognizable visual structure across domains under similar fidelity. We consider a larger fidelity gap, transferring policies learned from symbolic 2D maps to photorealistic observations. Closely related, GridToPix \cite{jain2021gridtopix} transfers knowledge from abstract gridworlds to visual environments through policy distillation. Our approach directly transfers the source policy through representation alignment, without target-domain policy training.

\subsection{Representation Alignment}
Vision foundation models (VFMs) provide transferable features for recognition and dense prediction \cite{clip,dinov2,dinov3,tschannen2025siglip2}. Research on linear representations \cite{park2023lrh, uselis2026compositional, fel2026into} and strong linear-probing results \cite{dinov2,dinov3} suggest that semantic information can be recovered from pretrained features through linear projections. Related work has explored shared representations across neural networks \cite{moschella2022relative, huh2024platonic} and modalities \cite{norelli2023asif}. In robot learning, Policy Stitching combines reusable policy modules \cite{policy_stitching}, while Perception Stitching aligns visual representations to reuse controllers across camera views \cite{jian2024perception}. Representation alignment has also enabled recombination of reinforcement learning encoders and policy heads \cite{ricciardi2023zero, ricciardi2025mapping}. We extend this direction to extreme visual fidelity gaps, aligning frozen VFM features from symbolic and photorealistic observations to transfer navigation policies.

\subsection{Multiview Learning}
Canonical Correlation Analysis (CCA) \cite{cca} identifies maximally correlated linear projections of paired observations. Regularized CCA improves estimation with limited samples \cite{rcca}, whereas Deep CCA learns nonlinear mappings through gradient-based optimization \cite{andrew2013dcca}. We instead use pretrained VFMs to extract nonlinear visual features and regularized CCA to align them across fidelity domains. This turns extreme cross-fidelity alignment into a gradient-free estimation problem with a closed-form solution, enabling direct policy transfer without additional policy optimization.
\section{Problem Setting} 
\label{sec: problem}

\noindent\textbf{Constructing a low-fidelity source environment.} In embodied navigation, many tasks can be implemented independently of visual realism. For example, an apartment's traversability can be reduced to a 2D floor plan. Such abstractions enable efficient procedural generation and simulation. Given the scene layout, object annotations, and agent pose, we can also render a low-fidelity symbolic counterpart of any target observation, yielding source-target pairs (\cref{fig: examples}).

\textbf{Transfer setting.}
We consider a low-fidelity source environment $\mathcal{E}_s$ and a high-fidelity target environment $\mathcal{E}_t$. Each environment $d \in \{s,t\}$ has a state space $\mathcal{S}_d$, action space $\mathcal{A}$, transition dynamics $T_d$, and observation function $\Omega_d: \mathcal{S}_d \rightarrow \mathcal{O}_d$. The environments share task goals and action definitions. The source approximates the target's task-relevant states and transitions through simple geometric and interaction rules, while their observation functions may differ drastically.

Our goal is to learn a policy entirely in $\mathcal{E}_s$ that transfers to $\mathcal{E}_t$ without target-domain policy training. We assume access to paired observations $\mathcal{D}_{\mathrm{pair}} =\{(o_i^s,o_i^t)\}_{i=1}^{N}$ where $o_i^s$ and $o_i^t$ represent the same target scene state in symbolic and photorealistic forms, respectively. These pairs are used exclusively for representation alignment. The policy is trained through interaction in $\mathcal{E}_s$ and deployed in $\mathcal{E}_t$ without further parameter updates.
\section{Representation Alignment for Transfer}
\label{sec: methods}

\begin{figure*}[t]
    \centering
    \includegraphics[width=\textwidth]{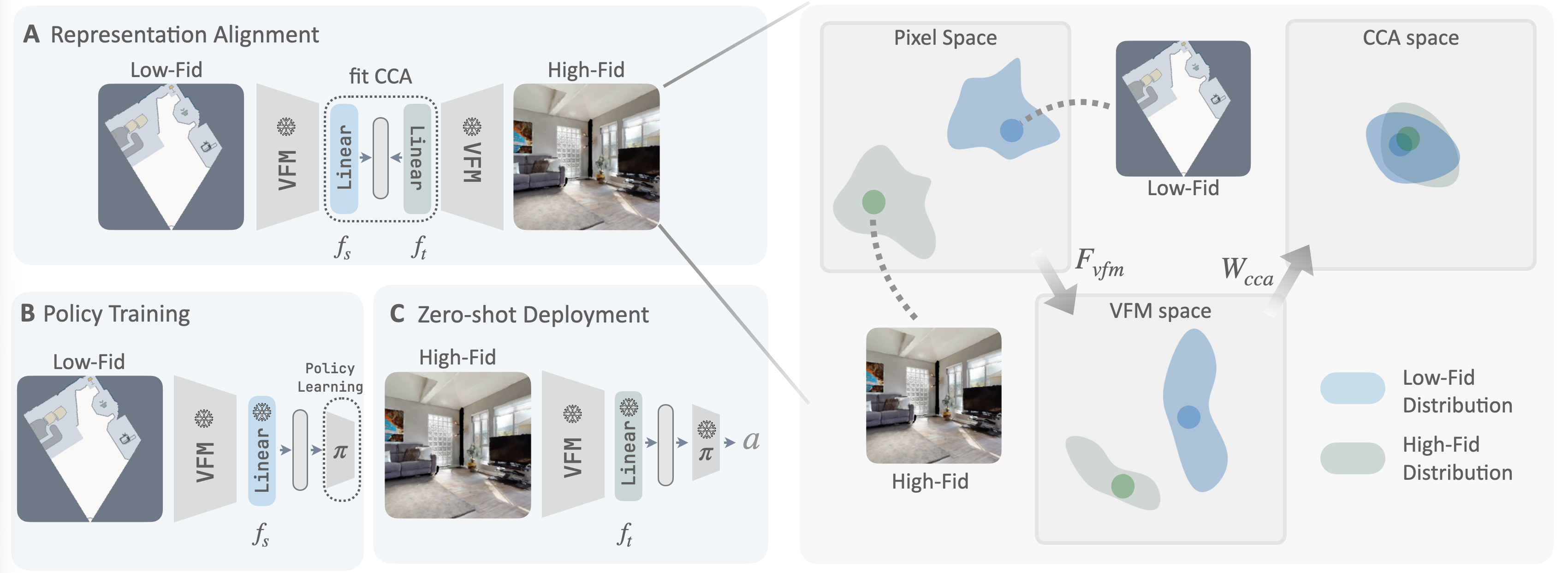}
    \caption{\textbf{Representation alignment for zero-shot policy transfer.} (A) Paired low- and high-fidelity observations are encoded with a frozen VFM and aligned through Canonical Correlation Analysis (CCA). (B) A navigation policy $\pi$ is trained entirely in the low-fidelity environment using aligned source features. (C) The trained policy transfers to photorealistic environments by switching to target-domain projection, without additional policy training.}
    \label{fig: method}
    \vspace{-5pt}
\end{figure*}

Transferring policies across extreme visual gaps requires consistent representations of task-relevant information. A policy trained directly on source environment observations may learn visual features that fail to carry over to a completely different visual domain. We address this by aligning frozen vision foundation model (VFM) features across domains before policy training. Our framework consists of three stages: collecting paired observations, aligning their representation, and training a policy entirely in the low-fidelity environment (\cref{fig: method}).

\subsection{Constructing Corresponding Observations}

We construct paired observations by recording states in the target environment and rendering their low-fidelity counterparts. To sample task-relevant states, we first train a preliminary policy in the source environment and roll it out in the target environment. These rollouts provide more task-directed exploration than random actions, without target-domain policy training.

For each visited state, we record the RGB observation, agent pose, and scene annotations in Habitat. Using the scene layout and object annotations, we render a corresponding symbolic observation consisting of a local, field-of-view-masked traversability map with object icons (\cref{fig: examples}). The resulting pairs capture the same underlying scene state across drastically different visual representations.

\subsection{Shared Representation Alignment}
We hypothesize that representation alignment across extreme fidelity gaps becomes much simpler in the VFM latent space. This is motivated by the observation that semantic concepts can often be recovered from VFM features by linear probing \cite{clip, dinov2, dinov3, tschannen2025siglip2}. Concretely, we expect that task-relevant states are largely linearly decodable from frozen VFM features of \emph{both} low- and high-fidelity observations. If this holds, a linear multiview method such as CCA \cite{cca} is sufficient to align the two domains. Since CCA reduces to a matrix decomposition with a closed-form solution, the alignment requires no gradient updates and can remain fixed during policy optimization.

Let $F(o)$ denote the frozen VFM features of observation $o$. We first mean-center the features and reduce their dimensionality using PCA to make covariance estimation tractable. We then apply regularized CCA (rCCA) \cite{rcca} to identify linear projections that maximize cross-domain correlation over the paired observations (\cref{fig: method}A). For each canonical component $k$, the CCA objective is
\begin{equation}
\max_{f_s^{(k)}, f_t^{(k)}}
\operatorname{Corr}_{i=1}^{N}
\left(
f_s^{(k)}({F}(o_i^s)),
f_t^{(k)}({F}(o_i^t))
\right),
\end{equation}
where $f_s^{(k)}$ and $f_t^{(k)}$ are domain-specific linear projections, subject to the standard CCA constraints. Intuitively, maximizing this dataset-level correlation encourages corresponding low- and high-fidelity samples to have similar projections. Ridge regularization stabilizes covariance estimation with limited data.

The top $K$ canonical components define the aligned representation:
\begin{equation}
z_d(o) = P_d(F(o)) =
\begin{bmatrix}
f_d^{(1)}({F}(o)) \\
\vdots \\
f_d^{(K)}({F}(o))
\end{bmatrix},
\quad d \in \{s,t\}.
\end{equation}
Here, $P_d$ incorporates feature centering, PCA, and rCCA into a single domain-specific projection. The alignment is computed in closed form without gradient-based optimization. We select the ridge regularization strength and the number of canonical components using held-out cross-domain retrieval accuracy, measured by cosine similarity between aligned observations.

\subsection{Source Policy Learning and Target Deployment}

After alignment, we train a reinforcement learning policy $\pi_\theta$ entirely in the source environment. Source observations are encoded using the frozen VFM and source projector (\cref{fig: method}B):
\begin{equation}
z_s = P_s(F(o_s)).
\end{equation}
The policy learns navigation behavior from $z_s$ and task-specific goal inputs, with no interaction with the target environment during policy optimization.

At deployment, target observations are encoded by the same VFM and the target-domain projector:
\begin{equation}
z_t = P_t(F(o_t)).
\end{equation}
The trained policy $\pi_\theta$ zero-shot operates on $z_t$ (\cref{fig: method}C). The VFM and both domain-specific projectors remain frozen throughout policy learning and deployment.

\begin{figure*}[t]
  \centering
   \includegraphics[width=\linewidth]{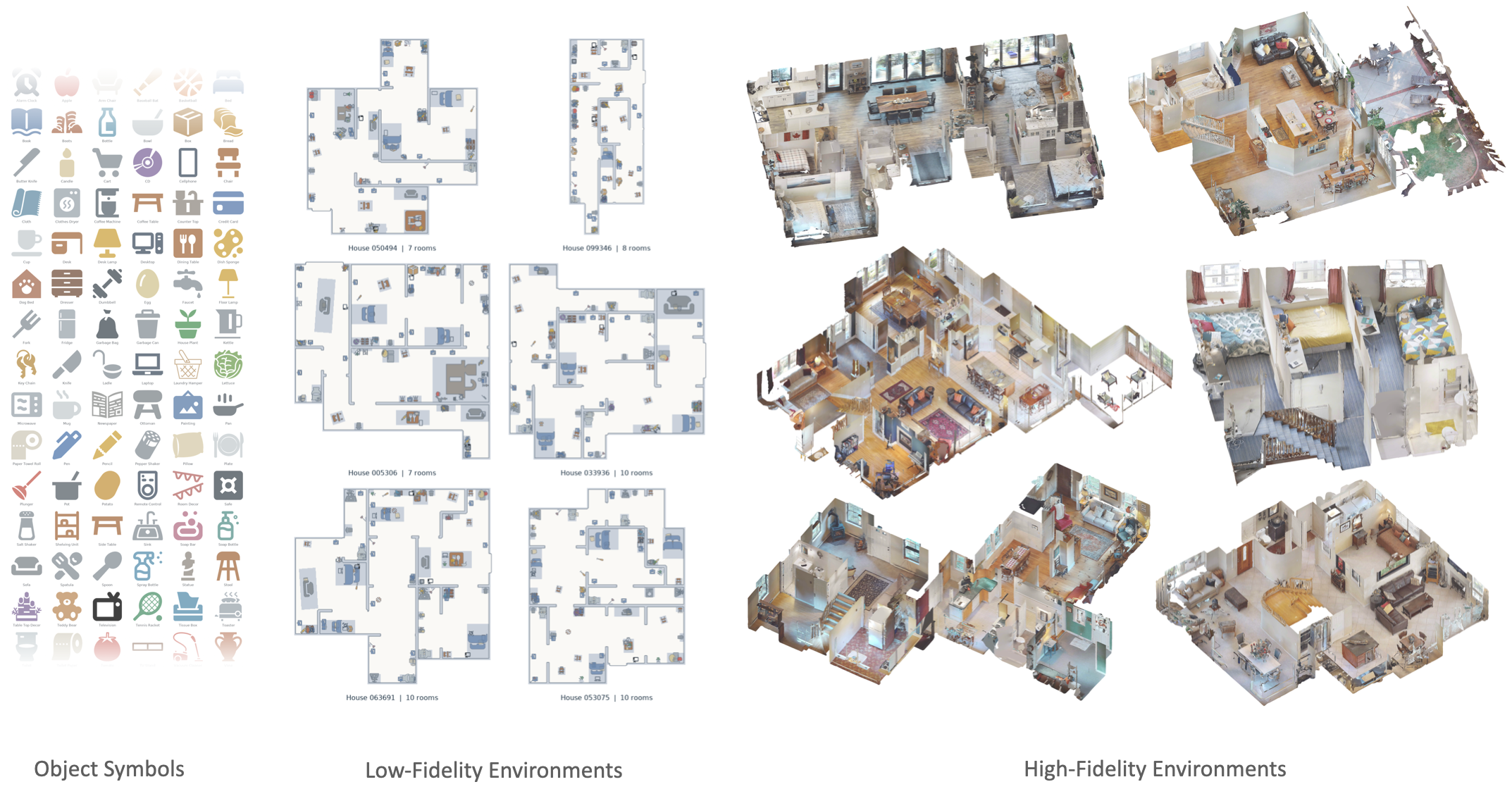}
   \caption{\textbf{Environment overview. Left:} Symbolic object icons used in the low-fidelity environment. \textbf{Middle:} Procedurally generated 2D source environments. \textbf{Right:} High-fidelity target environments.}
   \label{fig: envs_preview}
   \vspace{-5pt}
\end{figure*}

\section{Experiments}
\label{sec: experiments}

\subsection{Tasks and Evaluations}

We evaluated zero-shot policy transfer on two well-recognized embodied tasks: PointGoal Navigation (PointNav) and ObjectGoal Navigation (ObjectNav).

\noindent\textbf{PointNav} required the agent to navigate an unseen environment toward a goal specified by relative coordinates. We used 2,500 validation episodes from HM3Dv1 \cite{hm3d}. The policy received first-person RGB images and a GPS+PointGoal sensor indicating the goal direction, and selected from four actions: \{\textsc{MoveForward}, \textsc{TurnLeft}, \textsc{TurnRight}, \textsc{Stop\}}. An episode succeeded if the agent called \textsc{Stop} within the goal region. Episodes were limited to 500 steps.

\noindent\textbf{ObjectNav} required the agent to search for a specified object category in an unseen environment. We evaluated six categories: \{\textsc{Chair}, \textsc{Bed}, \textsc{HousePlant}, \textsc{Toilet}, \textsc{Television}, \textsc{Sofa\}}. We used the HM3Dv1 and HM3Dv2 \cite{hm3dsem} validation splits, with 2,000 and 1,000 episodes, respectively. The policy observed first-person RGB images, GPS+Compass sensors, and a goal-category embedding.

\begin{table*}[t]
    \centering
    \caption{\textbf{Zero-shot policy transfer results.} All policies were trained in low-fidelity source environments and evaluated in photorealistic target environments, without target-domain policy training. SR and SPL (\%) were averaged over three evaluation seeds. ``Pair'' refers to the number of observations used for alignment.}
    \label{tab:transfer}
    \begin{threeparttable}
    \setlength{\tabcolsep}{4pt}
    \begin{tabular}{@{}l@{\hspace{20pt}}l@{\hspace{24pt}}cc@{\hspace{24pt}}cc@{\hspace{24pt}}cc@{}}
        \toprule
        & & \multicolumn{2}{c}{PointNav (HM3Dv1)}
            & \multicolumn{2}{c}{ObjectNav (HM3Dv1)}
            & \multicolumn{2}{c}{ObjectNav (HM3Dv2)} \\
        \cmidrule(lr){3-4}\cmidrule(lr){5-6}\cmidrule(lr){7-8}
        Method & Pairs & SR & SPL & SR & SPL & SR & SPL \\
        \midrule
        E2E & None
            & $28.5 \pm 0.5$ & $18.4 \pm 0.5$
            & $0.3 \pm 0.1$ & $0.1 \pm 0.1$
            & $0.3 \pm 0.0$ & $0.1 \pm 0.0$ \\
        Pretrained & None
            & $5.1 \pm 0.1$ & $3.0 \pm 0.1$
            & $0.5 \pm 0.0$ & $0.1 \pm 0.0$
            & $0.6 \pm 0.2$ & $0.2 \pm 0.1$ \\

        \specialrule{0.1pt}{3pt}{3pt}

        Relative Rep \cite{ricciardi2023zero}\tnote{*} & 5k
            & $50.2 \pm 0.5$ & $34.9 \pm 0.5$
            & $9.3 \pm 0.2$ & $4.0 \pm 0.1$
            & $9.2 \pm 0.3$ & $3.3 \pm 0.1$ \\
        Ours & 5k
            & $\mathbf{71.9 \pm 0.6}$ & $\mathbf{53.0 \pm 0.2}$
            & $\mathbf{41.9 \pm 0.3}$ & $\mathbf{19.2 \pm 0.2}$
            & $\mathbf{49.2 \pm 0.8}$ & $\mathbf{19.7 \pm 0.5}$ \\

        \specialrule{0.1pt}{3pt}{3pt}

        Procrustes & 160k
            & $16.6 \pm 0.4$ & $10.2 \pm 0.4$
            & $6.0 \pm 0.2$ & $2.4 \pm 0.2$
            & $9.1 \pm 0.2$ & $2.9 \pm 0.1$ \\
        Regression & 160k
            & $76.2 \pm 0.5$ & $61.6 \pm 0.5$
            & $45.1 \pm 0.4$ & $20.9 \pm 0.2$
            & $52.8 \pm 1.7$ & $21.8 \pm 0.5$ \\
        Ours & 160k
            & $\mathbf{90.4 \pm 0.1}$ & $\mathbf{72.4 \pm 0.1}$
            & $\mathbf{52.6 \pm 0.4}$ & $\mathbf{26.7 \pm 0.3}$
            & $\mathbf{58.0 \pm 0.6}$ & $\mathbf{26.8 \pm 0.0}$ \\
        \bottomrule
    \end{tabular}
    \begin{tablenotes}[flushleft]
        \footnotesize
        \item[*] The dimensionality of relative representations grows with the number of anchors (data pairs). For computational feasibility, we compare it with our method using 5k pairs.
    \end{tablenotes}
    \end{threeparttable}
    \vspace{-10pt}
\end{table*}

\noindent\textbf{Baselines.} We first evaluated direct transfer without alignment. \emph{E2E} jointly trained the visual encoder and policy in the source environment. \emph{Pretrained} used a frozen VFM and trained only the policy head. We deployed both policies directly on target observations.

We also evaluated three alternative alignment methods that use paired observations. \emph{Relative Rep} \cite{ricciardi2023zero} represented each observation by its similarities to a set of anchors. The policy used source anchors during training and target anchors at deployment. \emph{Procrustes} and \emph{Regression} learned target$\rightarrow$source adapters for deploying source-trained policies in the target domain. Procrustes fitted an orthogonal transformation, while Regression fitted a linear mapping. Our method uses rCCA to project both domains into a shared space. We train the policy on projected source features and switch to the target projection at deployment. 

\noindent\textbf{Metrics.} Following Habitat \cite{hm3d}, we reported success rate (SR) and success weighted by path length (SPL).

\subsection{Environments and Models}
\label{subsec: exp_navigation}

\noindent\textbf{Source Environment.} We procedurally generated 100,000 house layouts using ProcTHOR \cite{deitkeprocthor} heuristics. Generation settings are listed in the Appendix \cref{tab:procthor_generation}. Each house was represented as a 2D traversability map with walls and symbolic object icons from Iconify~\cite{iconify} (\cref{fig: envs_preview}).

The agent observed a local top-down map masked to match Habitat's camera field of view. We used the same goal sensors and action space as Habitat. Start and goal positions were sampled randomly with a minimum separation of 1.0 m. Following Habitat, the training reward combined progress toward the goal, a step penalty, and a terminal success bonus. This abstraction preserved geometric navigation and object-search structure without requiring photorealistic rendering.

\begin{figure}[h]
  \centering
  \vspace{-8pt}
   \includegraphics[width=0.9\linewidth]{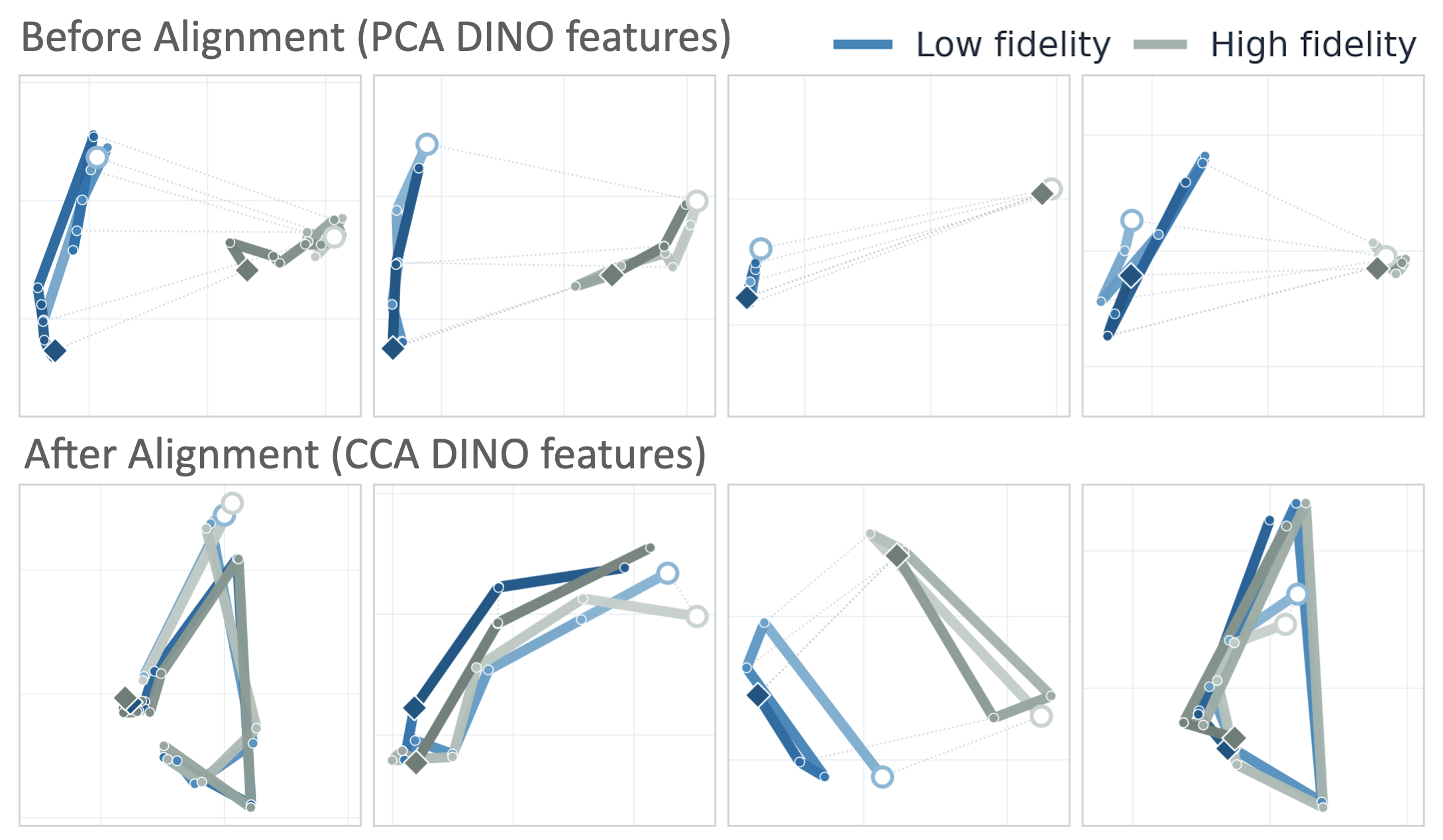}
   \caption{\textbf{Cross-fidelity trajectories alignment.} Four paired trajectories before alignment using PCA on DINO features (top) and after alignment using CCA on DINO features (bottom). Dotted lines connect corresponding frames.}
   \label{fig: trajectories}
\end{figure}

\noindent\textbf{Alignment and model architecture.}
Paired data was collected by recording observations and states in the training split of each dataset. No validation set data was used for alignment. We fitted the alignment using 160K paired observations, with data scaling analyzed in \cref{subsec: num_paired}. Qualitative visualizations of trajectories before and after alignment are shown in \cref{fig: trajectories}. We used DINOv3-B \cite{dinov3} as the frozen VFM. From its output, spatial tokens were average-pooled from a $14\times14$ grid to $7\times7$ and concatenated with the CLS and register tokens. Study on difference choices of feature processing is included in Appendix \cref{appendix: feature_process}. 
PCA reduced the flattened representation to 1,024 dimensions per domain, followed by rCCA to 128 dimensions. The aligned visual features and task inputs were fed to a two-layer LSTM with 512 hidden units, followed by policy and value heads. 

\noindent\textbf{Training.} We trained the preliminary collection policy and the aligned source policy with PPO using Variable Experience Rollouts (VER)~\cite{wijmans2022ver} for 400M environment steps. Hyperparameters are listed in Appendix \cref{tab:ver_hyperparams}.

\subsection{Results}

\noindent\textbf{Zero-shot policy transfer.} \cref{tab:transfer} reports transfer performance on photorealistic navigation. Both \emph{E2E} and \emph{Pretrained} achieved low SR and SPL, particularly on the challenging ObjectNav, indicating that neither source domain-specific feature nor general pretrained VFM features transfer to the target environment without alignment. With only 5K alignment pairs, our method achieved 71.9\% SR on PointNav, 41.9\% on HM3Dv1 and 49.2\% on HM3Dv2 ObjectNav, consistently higher than \emph{Relative Rep} at the same budget. Note that the dimensionality of relative representations grows with the number of paired data. For computational feasibility, we compare it with our method using 5K pairs. With 160K pairs, our method reached 90.4\% SR on PointNav, and 52.6\% and 58.0\% success on ObjectNav HM3Dv1 and v2, improving on the stronger baseline \emph{Regression} by 14.2, 7.5 and 5.2 points, respectively. SPL also increased by 10.8, 5.8 and 5.1 points. All policies were trained entirely in the symbolic source environment. These results demonstrated that representation alignment enabled policies learned from symbolic observations to operate effectively in photorealistic environments, and our method that finds shared task space with CCA was the most effective.

\begin{figure}[b]
  \centering
    \vspace{-8pt}
   \includegraphics[width=\linewidth]{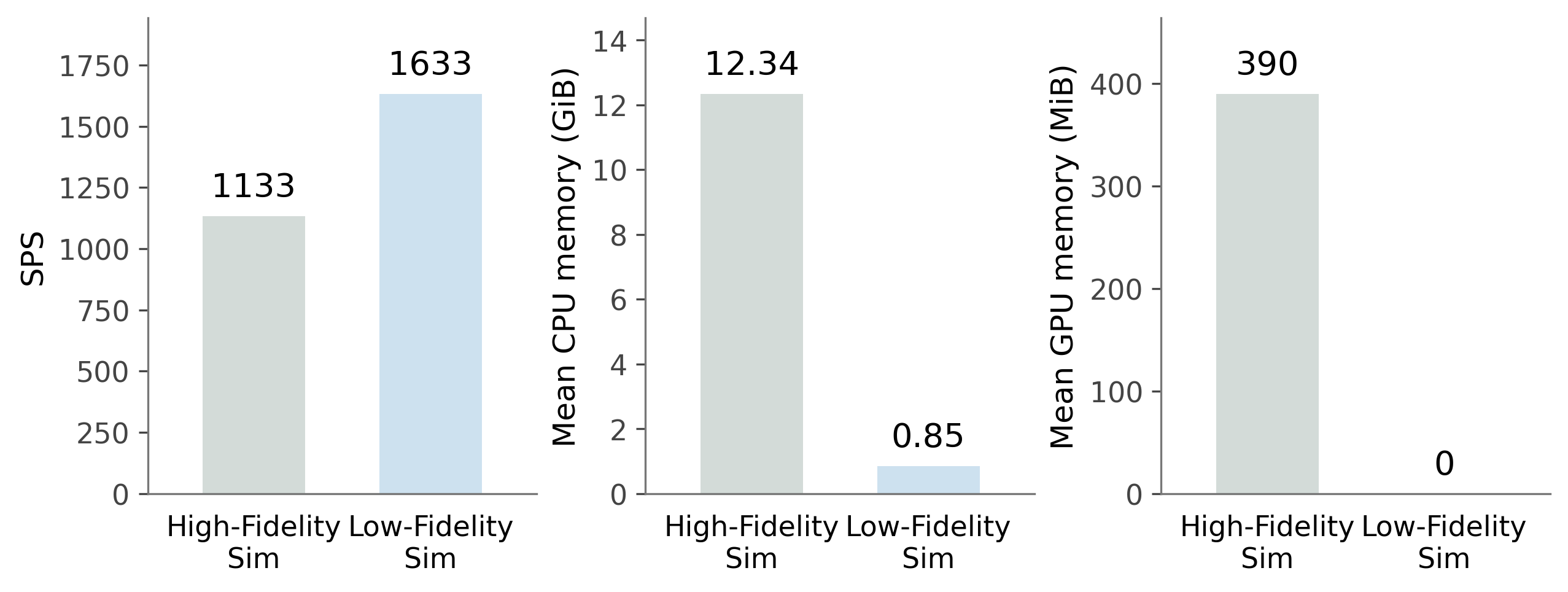}
   \caption{\textbf{Simulation efficiency.} Stepping throughput and memory usage of the low-fidelity simulator compared with Habitat under matched action sequences.}
   \label{fig: profile}
\end{figure}

\noindent\textbf{Simulation efficiency.} We compared the stepping throughput and memory usage of our low-fidelity simulator against Habitat \cite{habitat}. Habitat was configured with an RGB camera, with depth and semantic sensors disabled. Both simulators executed identical sequences of random forward and turning actions over 20 episodes, totaling 10,000 steps. Each used one CPU core, while Habitat additionally used an NVIDIA L40S GPU.

As shown in \cref{fig: profile}, our simulator achieved \textbf{44\% higher stepping throughput} while using only \textbf{6.8\% of Habitat's CPU memory}. Habitat also consumed 390 MiB of GPU memory, whereas our simulator required none. Our simulator loaded environments as 2D maps and implemented transitions using affine transformations and masking operations, avoiding the rendering overhead of 3D simulation.

\section{What Enables Successful Transfer?}
\label{sec:analysis}

We analyzed four factors affecting transfer: representation alignment, paired data, source structure, and visual features. Unless otherwise specified, experiments used ObjectNav with DINOv3-B, 160K alignment pairs, and ProcTHOR-100K-Hard  source environment.

\subsection{Representation Alignment Preserves Decisions}

If alignment worked as intended, a policy should make consistent decisions from low- and high-fidelity observations of the same state. To test this, we compared an unaligned and an aligned policy, both trained only in the low-fidelity environment with identical architectures consisting of a frozen VFM, a linear projection, and a policy head. The aligned policy used fixed CCA projections, while the unaligned policy learned its projection jointly with the policy head. We evaluated each policy on paired observations from both domains, resetting the recurrent state before each query to isolate the effect of visual inputs without confounding from accumulated history. 

\begin{table}[h]
    \centering
    \small
    \caption{\textbf{Cross-fidelity decision consistency.} Action agreement and KL divergence between policy outputs on paired low- and high-fidelity observations.}
    \label{tab: alignment}
    \begin{tabular}{lcc}
        \toprule
        & Action Agreement (\%) ${\uparrow}$  & KL Divergence ${\downarrow}$ \\
        \midrule
        Unaligned & 43.3 & 1.997 \\
        Aligned   & \textbf{83.5} & \textbf{0.461} \\
        \bottomrule
    \vspace{-5pt}
    \end{tabular}
\end{table}

\begin{figure}[h]
  \centering
   \includegraphics[width=\linewidth]{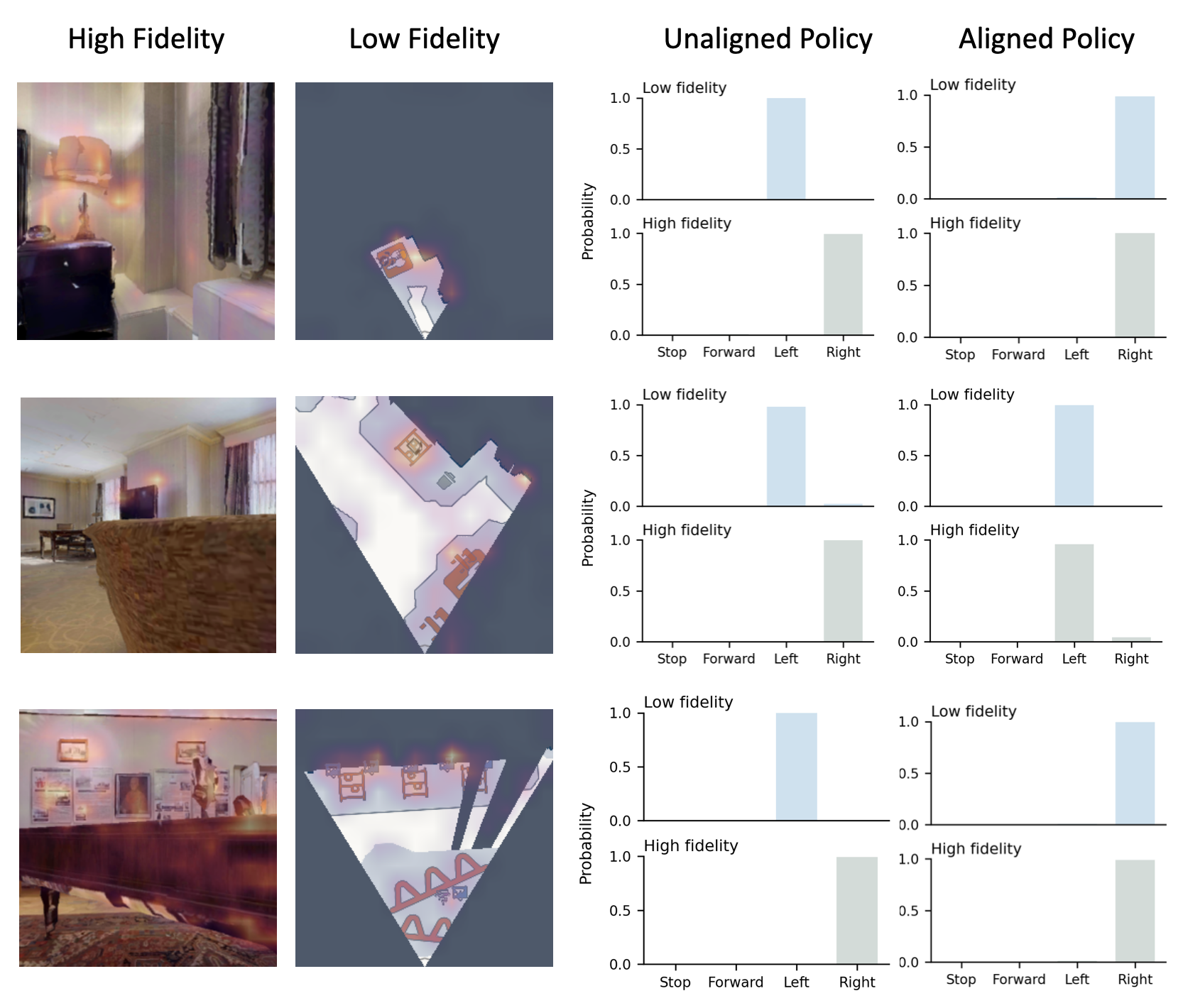}
   \caption{\textbf{Decisions across fidelity domains.} Paired realistic and symbolic observations with Grad-CAM \cite{selvaraju2017grad} visualizations and corresponding action distributions. The aligned policy selected consistent actions across both domains in all three examples.}
   \label{fig: qualitative}
    \vspace{-5pt}
\end{figure}

As shown in \cref{tab: alignment}, alignment increased cross-fidelity action agreement  from 43.3\% to 83.5\%, and reduced the average KL divergence between the two action distributions from 1.997 to 0.461. These results indicated that aligned representations enabled more consistent decisions across drastically different visual observations. \cref{fig: qualitative} further illustrates this behavior. Grad-CAM \cite{selvaraju2017grad} highlighted corresponding object and scene regions across domains, and aligned policy output same actions for the two views.

\subsection{Data-Efficient Alignment}
\label{subsec: num_paired}

\begin{figure}[h]
  \centering
   \includegraphics[width=0.85\linewidth]{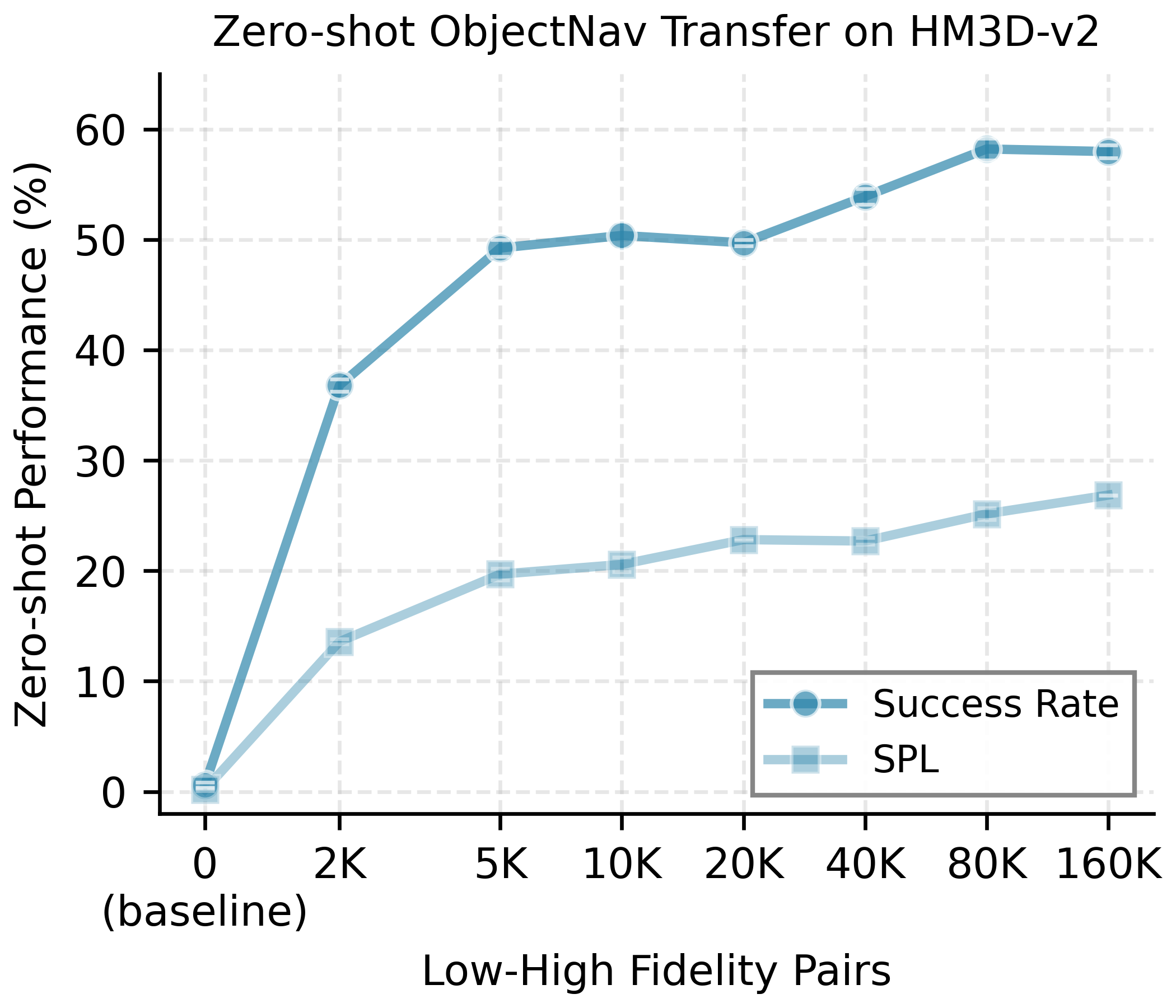}
   \caption{\textbf{Alignment data scaling.} ObjectNav SR and SPL across different number of paired observations. CCA projections and source policies were independently trained for each budget. Points show individual evaluations.}
   \vspace{-10pt}
   \label{fig: scale}
\end{figure}

We investigated how the number of paired observations affected transfer performance. We uniformly sampled subsets of different sizes, refitted the CCA projections, and retrained the source policy for each alignment budget. As shown in \cref{fig: scale}, ObjectNav performance improved with more alignment pairs. With only 5,000 pairs, the policy achieved 49.2\% SR on HM3Dv2 ObjectNav, compared with 58.0\% using 160K pairs (\cref{tab:transfer}). This showed that substantial transfer performance could be achieved with a very limited paired data.

\subsection{What Source Structure Transfers?} 

We investigated whether object relationships in source environments contributed to transfer beyond geometric navigation. We compared three settings: \emph{Full Context} retained all object symbols; \emph{No Context} removed non-goal objects from source training and abstract alignment observations; and \emph{Random Context} replaced non-goal object categories with randomly selected categories during source training.

\begin{table}[h]
    \centering
    \small
    \caption{\textbf{Effect of semantic context.} ObjectNav transfer with different source object-context representations.}
    \label{tab:semantic_context}
    \begin{tabular}{@{}lcc@{}}
        \toprule
        Context & SR (\%) & SPL (\%) \\
        \midrule 
        No Context & $57.7\pm1.5$ & $24.3\pm0.6$ \\
        Random Context & $52.0 \pm 1.0$ & $22.0 \pm 0.5$ \\
        Full Context & $\mathbf{58.0\pm0.6}$ & $\mathbf{26.9\pm0.0}$ \\
        \bottomrule
    \end{tabular}
\end{table}

As shown in \cref{tab:semantic_context}, removing contextual objects had little effect on SR (58.0\% to 57.7\%) but reduced SPL from 26.9\% to 24.3\%. Randomizing object categories caused larger drops to 52.0\% SR and 22.0\% SPL. These results suggested that geometric structure supported much of the transferred behavior, while consistent object context contributed to navigation efficiency and helped avoid misleading semantic cues.

\subsection{Effect of Source Environment Diversity}

The simplicity of low-fidelity source environments made it easy to expand the training distribution through procedural generation. We compared the original ProcTHOR-10K \cite{deitkeprocthor} source with ProcTHOR-100K-Hard, which combined a larger set of layouts with generation settings favoring more complex environments. The expanded source increased SR from 43.2\% to 58.0\% and SPL from 18.5\% to 26.9\% (\cref{tab:training_datasets}). These results highlighted the value of richer procedurally generated training environments for cross-fidelity transfer.

\begin{table}[h]
    \centering
    \small
    \caption{\textbf{Source environment distribution.} ObjectNav transfer from the original ProcTHOR-10K layouts and the larger ProcTHOR-100K-Hard collection.}
    \label{tab:training_datasets}
    \begin{tabular}{@{}lcc@{}}
        \toprule
        Dataset & SR (\%) & SPL (\%) \\
        \midrule
        ProcTHOR-10K & $43.2\pm0.3$ & $18.5\pm0.1$ \\
        ProcTHOR-100K-Hard & $\mathbf{58.0\pm0.6}$ & $\mathbf{26.9\pm0.0}$ \\
        \bottomrule
    \vspace{-15pt}
    \end{tabular}
\end{table}

\subsection{Choice of Vision Foundation Model}

We evaluated several pretrained visual encoders with independently fitted CCA projections (\cref{tab:encoders}). DINOv3-B achieved the highest transfer performance at 58.0\% SR and 26.9\% SPL, closely followed by DINOv3-L. SigLIP2-B and DINOv3-S also achieved substantial transfer, with 49.7\% and 47.0\% SR, respectively. In contrast, ImageNet-pretrained ResNet-101 achieved only 15.0\% SR. These differences highlighted the importance of the generality of pretrained visual representations for transfer across extreme fidelity gaps.

\begin{table}[t]
    \centering
    \small
    \caption{\textbf{Choice of vision encoder.} ObjectNav transfer using frozen encoders with independently fitted CCA projections.}
    \label{tab:encoders}
    \begin{tabular}{@{}lcc@{}}
        \toprule
        Encoder & SR (\%) & SPL (\%) \\
        \midrule
        ResNet-101 (ImageNet) & $15.0\pm0.3$ & $4.1\pm0.2$ \\
        SigLIP2-B & $49.7\pm1.0$ & $20.6\pm0.5$ \\
        DINOv3-S & $47.0\pm1.0$ & $20.4\pm0.5$ \\
        DINOv3-B & $\mathbf{58.0\pm0.6}$ & $\mathbf{26.9\pm0.0}$ \\
        DINOv3-L & $56.2\pm0.9$ & $25.2\pm0.5$ \\
        \bottomrule
    \end{tabular}
    \vspace{-8pt}
\end{table}

\begin{figure}[h!]
    \vspace{-5pt}
    \centering
    \includegraphics[width=0.7\linewidth]{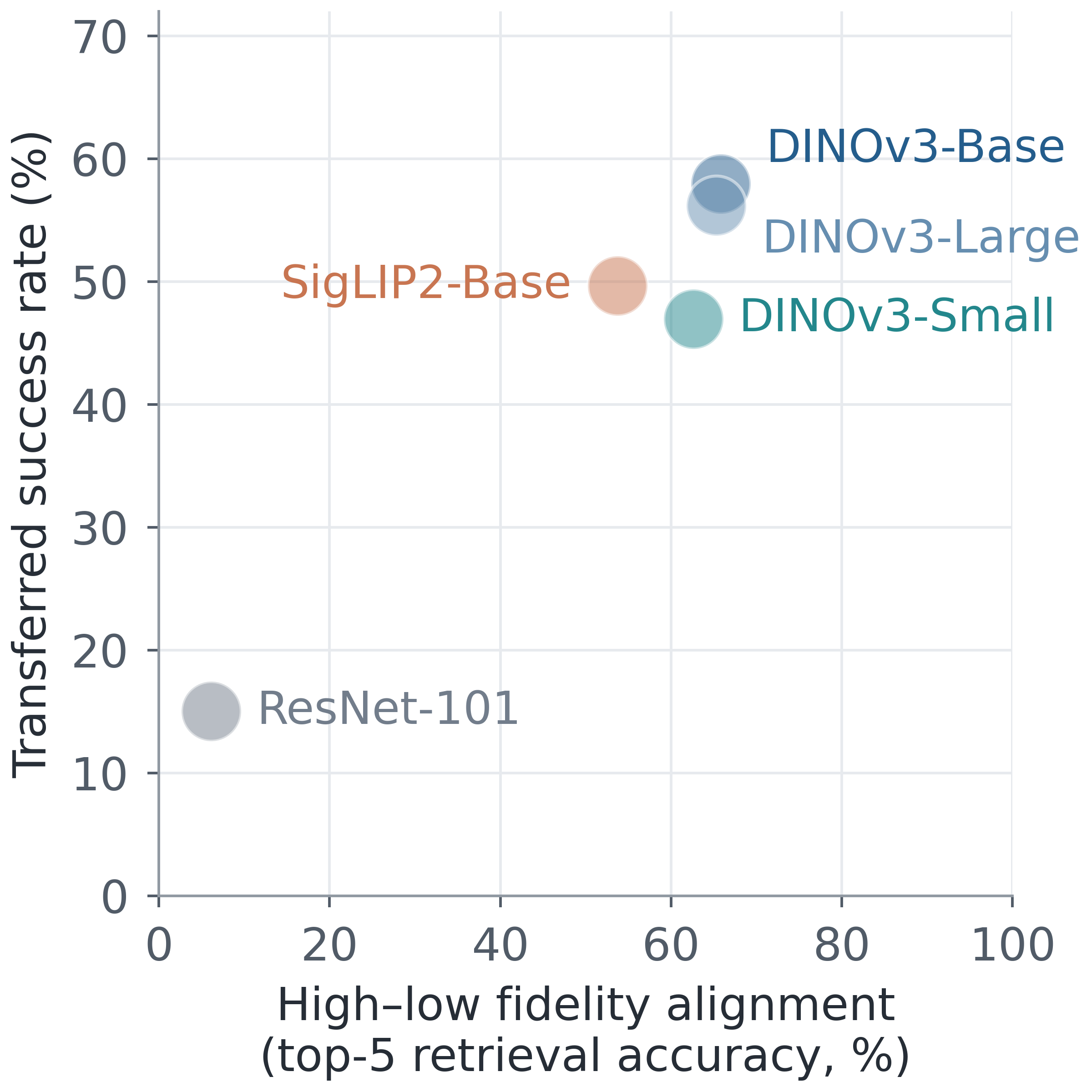}
    \caption{\textbf{Alignment quality and policy transfer.} Held-out top-5 cross-domain retrieval accuracy versus ObjectNav success across visual encoders.}
    \label{fig:retrieval_transfer}
    \vspace{-12pt}
\end{figure}

\noindent\textbf{Alignment quality and transfer.} We further examined the relationship between representation alignment and policy performance. We measured alignment quality using held-out top-5 cross-domain retrieval accuracy in the CCA space. As shown in \cref{fig:retrieval_transfer}, encoders with higher retrieval accuracy generally achieved better ObjectNav success, suggesting that cross-fidelity feature correspondence was associated with successful policy transfer.

\section{Conclusions}
\label{sec: conclusions}
We present a framework for zero-shot navigation policy transfer from abstract 2D environments to photorealistic scenes. By aligning frozen vision foundation model features through CCA, policies trained entirely on symbolic observations transferred to realistic environments without additional policy training. Our results demonstrated that transferable navigation behavior can be learned with substantially less visual realism, while benefiting from efficient procedural generation and simulation. These findings suggest that learning navigation behavior and adapting visual representations can be decoupled, reducing the dependence of embodied policy learning on high-fidelity environments. Future work will explore transfer across different dynamics and representation alignment without paired observations.

\section{Acknowledgement}

This work is supported by DARPA TIAMAT program under award HR00112490419, ARO under award W911NF2410405, ARL STRONG program under awards W911NF2320182, W911NF2220113, and W911NF242021, and the DUSON-Pratt Pilot Program at Duke University.
{
    \small
    \bibliographystyle{ieeenat_fullname}
    \bibliography{main}

\begin{thebibliography}{1}
\providecommand{\natexlab}[1]{#1}
\providecommand{\url}[1]{\texttt{#1}}
\expandafter\ifx\csname urlstyle\endcsname\relax
  \providecommand{\doi}[1]{doi: #1}\else
  \providecommand{\doi}{doi: \begingroup \urlstyle{rm}\Url}\fi

\bibitem[Wang et~al.(2026)Wang, Luo, Huang, Xu, Wang, Wang, Ma, Yang, Mei, Wei, et~al.]{wang2026lightnav}
Shaoan Wang, Aocheng Luo, Fei Huang, Jingyi Xu, Xiaoyang Wang, Yueyu Wang, Qianli Ma, Fan Yang, Ran Mei, Jia Wei, et~al.
\newblock Lightnav-0: Eliciting vlm spatial intelligence for generalist embodied navigation.
\newblock \emph{arXiv preprint arXiv:2608.30935}, 2026.

\end{thebibliography}


\begin{thebibliography}{40}
\providecommand{\natexlab}[1]{#1}
\providecommand{\url}[1]{\texttt{#1}}
\expandafter\ifx\csname urlstyle\endcsname\relax
  \providecommand{\doi}[1]{doi: #1}\else
  \providecommand{\doi}{doi: \begingroup \urlstyle{rm}\Url}\fi

\bibitem[Alghonaim and Johns(2021)]{alghonaim2021benchmarking}
Raghad Alghonaim and Edward Johns.
\newblock Benchmarking domain randomisation for visual sim-to-real transfer.
\newblock In \emph{2021 IEEE international conference on robotics and automation (ICRA)}, pages 12802--12808. IEEE, 2021.

\bibitem[Andrew et~al.(2013)Andrew, Arora, Bilmes, and Livescu]{andrew2013dcca}
Galen Andrew, Raman Arora, Jeff Bilmes, and Karen Livescu.
\newblock Deep canonical correlation analysis.
\newblock In \emph{International conference on machine learning}, pages 1247--1255. PMLR, 2013.

\bibitem[Andrychowicz et~al.(2020)Andrychowicz, Baker, Chociej, Jozefowicz, McGrew, Pachocki, Petron, Plappert, Powell, Ray, et~al.]{andrychowicz2020learning}
OpenAI:~Marcin Andrychowicz, Bowen Baker, Maciek Chociej, Rafal Jozefowicz, Bob McGrew, Jakub Pachocki, Arthur Petron, Matthias Plappert, Glenn Powell, Alex Ray, et~al.
\newblock Learning dexterous in-hand manipulation.
\newblock \emph{The International Journal of Robotics Research}, 39\penalty0 (1):\penalty0 3--20, 2020.

\bibitem[Berges et~al.(2023)Berges, Szot, Chaplot, Gokaslan, Mottaghi, Batra, and Undersander]{berges2023galactic}
Vincent-Pierre Berges, Andrew Szot, Devendra~Singh Chaplot, Aaron Gokaslan, Roozbeh Mottaghi, Dhruv Batra, and Eric Undersander.
\newblock Galactic: Scaling end-to-end reinforcement learning for rearrangement at 100k steps-per-second.
\newblock In \emph{2023 IEEE/CVF Conference on Computer Vision and Pattern Recognition (CVPR)}, pages 13767--13777. IEEE, 2023.

\bibitem[Deitke et~al.(2022)Deitke, VanderBilt, Herrasti, Weihs, Ehsani, Salvador, Han, Kolve, Kembhavi, and Mottaghi]{deitkeprocthor}
Matt Deitke, Eli VanderBilt, Alvaro Herrasti, Luca Weihs, Kiana Ehsani, Jordi Salvador, Winson Han, Eric Kolve, Aniruddha Kembhavi, and Roozbeh Mottaghi.
\newblock Procthor: Large-scale embodied ai using procedural generation.
\newblock \emph{Advances in neural information processing systems}, 35:\penalty0 5982--5994, 2022.

\bibitem[Dosovitskiy et~al.(2017)Dosovitskiy, Ros, Codevilla, Lopez, and Koltun]{dosovitskiy2017carla}
Alexey Dosovitskiy, German Ros, Felipe Codevilla, Antonio Lopez, and Vladlen Koltun.
\newblock Carla: An open urban driving simulator.
\newblock In \emph{Conference on robot learning}, pages 1--16. PMLR, 2017.

\bibitem[Fel et~al.(2026)Fel, Wang, Lepori, Kowal, Lee, Balestriero, Joseph, Lubana, Konkle, Ba, et~al.]{fel2026into}
Thomas Fel, Binxu Wang, Michael Lepori, Matthew Kowal, Andrew Lee, Randall Balestriero, Sonia Joseph, Ekdeep~Singh Lubana, Talia Konkle, Demba Ba, et~al.
\newblock Into the rabbit hull: From task-relevant concepts in dino to minkowski geometry.
\newblock In \emph{International Conference on Learning Representations}, pages 154538--154584, 2026.

\bibitem[Galazka et~al.(2021)Galazka, Niemirepo, and Vanne]{galazka2021cithrus2}
Emilian Galazka, Teo~T Niemirepo, and Jarno Vanne.
\newblock Cithrus2: Open-source photorealistic 3d framework for driving and traffic simulation in real time.
\newblock In \emph{2021 IEEE International Intelligent Transportation Systems Conference (ITSC)}, pages 3284--3291. IEEE, 2021.

\bibitem[Gong et~al.(2023)Gong, Huang, Zhao, Geng, Gao, Wu, Ai, Zhou, Terzopoulos, Zhu, et~al.]{gong2023arnold}
Ran Gong, Jiangyong Huang, Yizhou Zhao, Haoran Geng, Xiaofeng Gao, Qingyang Wu, Wensi Ai, Ziheng Zhou, Demetri Terzopoulos, Song-Chun Zhu, et~al.
\newblock Arnold: A benchmark for language-grounded task learning with continuous states in realistic 3d scenes.
\newblock In \emph{Proceedings of the IEEE/CVF International Conference on Computer Vision}, pages 20483--20495, 2023.

\bibitem[Hotelling(1992)]{cca}
Harold Hotelling.
\newblock Relations between two sets of variates.
\newblock In \emph{Breakthroughs in statistics: methodology and distribution}, pages 162--190. Springer, 1992.

\bibitem[Huh et~al.(2024)Huh, Cheung, Wang, and Isola]{huh2024platonic}
Minyoung Huh, Brian Cheung, Tongzhou Wang, and Phillip Isola.
\newblock The platonic representation hypothesis.
\newblock \emph{arXiv preprint arXiv:2405.07987}, 2024.

\bibitem[{Iconify}(2026)]{iconify}
{Iconify}.
\newblock Iconify: Universal icon framework.
\newblock \url{https://iconify.design/}, 2026.
\newblock Accessed: 2026-11-14.

\bibitem[Jain et~al.(2021)Jain, Liu, Lazebnik, Kembhavi, Weihs, and Schwing]{jain2021gridtopix}
Unnat Jain, Iou-Jen Liu, Svetlana Lazebnik, Aniruddha Kembhavi, Luca Weihs, and Alexander~G Schwing.
\newblock Gridtopix: Training embodied agents with minimal supervision.
\newblock In \emph{Proceedings of the IEEE/CVF International Conference on Computer Vision}, pages 15141--15151, 2021.

\bibitem[Jian et~al.()Jian, Lee, Bell, Zavlanos, and Chen]{policy_stitching}
Pingcheng Jian, Easop Lee, Zachary Bell, Michael~M Zavlanos, and Boyuan Chen.
\newblock Policy stitching: Learning transferable robot policies.
\newblock In \emph{7th Annual Conference on Robot Learning}.

\bibitem[Jian et~al.(2024)Jian, Lee, Bell, Zavlanos, and Chen]{jian2024perception}
Pingcheng Jian, Easop Lee, Zachary Bell, Michael~M Zavlanos, and Boyuan Chen.
\newblock Perception stitching: Zero-shot perception encoder transfer for visuomotor robot policies.
\newblock \emph{arXiv preprint arXiv:2406.19971}, 2024.

\bibitem[Laskin et~al.(2020)Laskin, Srinivas, and Abbeel]{laskin2020curl}
Michael Laskin, Aravind Srinivas, and Pieter Abbeel.
\newblock Curl: Contrastive unsupervised representations for reinforcement learning.
\newblock In \emph{International conference on machine learning}, pages 5639--5650. PMLR, 2020.

\bibitem[Li et~al.(2023)Li, Zhang, Wong, Gokmen, Srivastava, Mart{\'\i}n-Mart{\'\i}n, Wang, Levine, Lingelbach, Sun, et~al.]{li2023behavior}
Chengshu Li, Ruohan Zhang, Josiah Wong, Cem Gokmen, Sanjana Srivastava, Roberto Mart{\'\i}n-Mart{\'\i}n, Chen Wang, Gabrael Levine, Michael Lingelbach, Jiankai Sun, et~al.
\newblock Behavior-1k: A benchmark for embodied ai with 1,000 everyday activities and realistic simulation.
\newblock In \emph{Conference on Robot Learning}, pages 80--93. PMLR, 2023.

\bibitem[Moschella et~al.(2022)Moschella, Maiorca, Fumero, Norelli, Locatello, and Rodol{\`a}]{moschella2022relative}
Luca Moschella, Valentino Maiorca, Marco Fumero, Antonio Norelli, Francesco Locatello, and Emanuele Rodol{\`a}.
\newblock Relative representations enable zero-shot latent space communication.
\newblock \emph{arXiv preprint arXiv:2209.15430}, 2022.

\bibitem[M{\"u}ller et~al.(2018)M{\"u}ller, Casser, Lahoud, Smith, and Ghanem]{muller2018sim4cv}
Matthias M{\"u}ller, Vincent Casser, Jean Lahoud, Neil Smith, and Bernard Ghanem.
\newblock Sim4cv: A photo-realistic simulator for computer vision applications.
\newblock \emph{International Journal of Computer Vision}, 126\penalty0 (9):\penalty0 902--919, 2018.

\bibitem[Norelli et~al.(2023)Norelli, Fumero, Maiorca, Moschella, Rodola, and Locatello]{norelli2023asif}
Antonio Norelli, Marco Fumero, Valentino Maiorca, Luca Moschella, Emanuele Rodola, and Francesco Locatello.
\newblock Asif: Coupled data turns unimodal models to multimodal without training.
\newblock \emph{Advances in Neural Information Processing Systems}, 36:\penalty0 15303--15319, 2023.

\bibitem[Oquab et~al.()Oquab, Darcet, Moutakanni, Vo, Szafraniec, Khalidov, Fernandez, HAZIZA, Massa, El-Nouby, et~al.]{dinov2}
Maxime Oquab, Timoth{\'e}e Darcet, Th{\'e}o Moutakanni, Huy~V Vo, Marc Szafraniec, Vasil Khalidov, Pierre Fernandez, Daniel HAZIZA, Francisco Massa, Alaaeldin El-Nouby, et~al.
\newblock Dinov2: Learning robust visual features without supervision.
\newblock \emph{Transactions on Machine Learning Research}.

\bibitem[Park et~al.(2023)Park, Choe, and Veitch]{park2023lrh}
Kiho Park, Yo~Joong Choe, and Victor Veitch.
\newblock The linear representation hypothesis and the geometry of large language models.
\newblock \emph{arXiv preprint arXiv:2311.03658}, 2023.

\bibitem[Radford et~al.(2021)Radford, Kim, Hallacy, Ramesh, Goh, Agarwal, Sastry, Askell, Mishkin, Clark, et~al.]{clip}
Alec Radford, Jong~Wook Kim, Chris Hallacy, Aditya Ramesh, Gabriel Goh, Sandhini Agarwal, Girish Sastry, Amanda Askell, Pamela Mishkin, Jack Clark, et~al.
\newblock Learning transferable visual models from natural language supervision.
\newblock In \emph{International conference on machine learning}, pages 8748--8763. PmLR, 2021.

\bibitem[Ramakrishnan et~al.()Ramakrishnan, Gokaslan, Wijmans, Maksymets, Clegg, Turner, Undersander, Galuba, Westbury, Chang, et~al.]{hm3d}
Santhosh~Kumar Ramakrishnan, Aaron Gokaslan, Erik Wijmans, Oleksandr Maksymets, Alexander Clegg, John~M Turner, Eric Undersander, Wojciech Galuba, Andrew Westbury, Angel~X Chang, et~al.
\newblock Habitat-matterport 3d dataset (hm3d): 1000 large-scale 3d environments for embodied ai.
\newblock In \emph{Thirty-fifth Conference on Neural Information Processing Systems Datasets and Benchmarks Track (Round 2)}.

\bibitem[Ricciardi et~al.()Ricciardi, Maiorca, Moschella, and Rodol{\`a}]{ricciardi2023zero}
Antonio~Pio Ricciardi, Valentino Maiorca, Luca Moschella, and Emanuele Rodol{\`a}.
\newblock Zero-shot stitching in reinforcement learning using relative representations.
\newblock In \emph{Sixteenth European Workshop on Reinforcement Learning}.

\bibitem[Ricciardi et~al.(2025)Ricciardi, Maiorca, Moschella, Marin, and Rodol{\`a}]{ricciardi2025mapping}
Antonio~Pio Ricciardi, Valentino Maiorca, Luca Moschella, Riccardo Marin, and Emanuele Rodol{\`a}.
\newblock Mapping representations in reinforcement learning via semantic alignment for zero-shot stitching.
\newblock \emph{arXiv preprint arXiv:2503.01881}, 2025.

\bibitem[Sadeghi and Levine(2016)]{sadeghi2016cad2rl}
Fereshteh Sadeghi and Sergey Levine.
\newblock Cad2rl: Real single-image flight without a single real image.
\newblock \emph{arXiv preprint arXiv:1611.04201}, 2016.

\bibitem[Savva et~al.(2019)Savva, Kadian, Maksymets, Zhao, Wijmans, Jain, Straub, Liu, Koltun, Malik, et~al.]{habitat}
Manolis Savva, Abhishek Kadian, Oleksandr Maksymets, Yili Zhao, Erik Wijmans, Bhavana Jain, Julian Straub, Jia Liu, Vladlen Koltun, Jitendra Malik, et~al.
\newblock Habitat: A platform for embodied ai research.
\newblock In \emph{Proceedings of the IEEE/CVF international conference on computer vision}, pages 9339--9347, 2019.

\bibitem[Selvaraju et~al.(2017)Selvaraju, Cogswell, Das, Vedantam, Parikh, and Batra]{selvaraju2017grad}
Ramprasaath~R Selvaraju, Michael Cogswell, Abhishek Das, Ramakrishna Vedantam, Devi Parikh, and Dhruv Batra.
\newblock Grad-cam: Visual explanations from deep networks via gradient-based localization.
\newblock In \emph{Proceedings of the IEEE international conference on computer vision}, pages 618--626, 2017.

\bibitem[Shah et~al.(2017)Shah, Dey, Lovett, and Kapoor]{shah2017airsim}
Shital Shah, Debadeepta Dey, Chris Lovett, and Ashish Kapoor.
\newblock Airsim: High-fidelity visual and physical simulation for autonomous vehicles.
\newblock In \emph{Field and service robotics: Results of the 11th international conference}, pages 621--635. Springer, 2017.

\bibitem[Shen et~al.(2021)Shen, Xia, Li, Mart{\'\i}n-Mart{\'\i}n, Fan, Wang, P{\'e}rez-D’Arpino, Buch, Srivastava, Tchapmi, et~al.]{shen2021igibson}
Bokui Shen, Fei Xia, Chengshu Li, Roberto Mart{\'\i}n-Mart{\'\i}n, Linxi Fan, Guanzhi Wang, Claudia P{\'e}rez-D’Arpino, Shyamal Buch, Sanjana Srivastava, Lyne Tchapmi, et~al.
\newblock igibson 1.0: A simulation environment for interactive tasks in large realistic scenes.
\newblock In \emph{2021 IEEE/RSJ International Conference on Intelligent Robots and Systems (IROS)}, pages 7520--7527. IEEE, 2021.

\bibitem[Sim{\'e}oni et~al.(2025)Sim{\'e}oni, Vo, Seitzer, Baldassarre, Oquab, Jose, Khalidov, Szafraniec, Yi, Ramamonjisoa, et~al.]{dinov3}
Oriane Sim{\'e}oni, Huy~V Vo, Maximilian Seitzer, Federico Baldassarre, Maxime Oquab, Cijo Jose, Vasil Khalidov, Marc Szafraniec, Seungeun Yi, Micha{\"e}l Ramamonjisoa, et~al.
\newblock Dinov3.
\newblock \emph{arXiv preprint arXiv:2508.10104}, 2025.

\bibitem[Tschannen et~al.(2025)Tschannen, Gritsenko, Wang, Naeem, Alabdulmohsin, Parthasarathy, Evans, Beyer, Xia, Mustafa, et~al.]{tschannen2025siglip2}
Michael Tschannen, Alexey Gritsenko, Xiao Wang, Muhammad~Ferjad Naeem, Ibrahim Alabdulmohsin, Nikhil Parthasarathy, Talfan Evans, Lucas Beyer, Ye Xia, Basil Mustafa, et~al.
\newblock Siglip 2: Multilingual vision-language encoders with improved semantic understanding, localization, and dense features.
\newblock \emph{arXiv preprint arXiv:2502.14786}, 2025.

\bibitem[Uselis et~al.(2026)Uselis, Dittadi, and Oh]{uselis2026compositional}
Arnas Uselis, Andrea Dittadi, and Seong~Joon Oh.
\newblock Compositional generalization requires linear, orthogonal representations in vision embedding models.
\newblock \emph{arXiv preprint arXiv:2602.24264}, 2026.

\bibitem[Vinod(1976)]{rcca}
Hrishikesh~D Vinod.
\newblock Canonical ridge and econometrics of joint production.
\newblock \emph{Journal of econometrics}, 4\penalty0 (2):\penalty0 147--166, 1976.

\bibitem[Wijmans et~al.(2022)Wijmans, Essa, and Batra]{wijmans2022ver}
Erik Wijmans, Irfan Essa, and Dhruv Batra.
\newblock Ver: Scaling on-policy rl leads to the emergence of navigation in embodied rearrangement.
\newblock \emph{Advances in neural information processing systems}, 35:\penalty0 7727--7740, 2022.

\bibitem[Yadav et~al.(2023)Yadav, Ramrakhya, Ramakrishnan, Gervet, Turner, Gokaslan, Maestre, Chang, Batra, Savva, et~al.]{hm3dsem}
Karmesh Yadav, Ram Ramrakhya, Santhosh~Kumar Ramakrishnan, Theo Gervet, John Turner, Aaron Gokaslan, Noah Maestre, Angel~Xuan Chang, Dhruv Batra, Manolis Savva, et~al.
\newblock Habitat-matterport 3d semantics dataset.
\newblock In \emph{Proceedings of the IEEE/CVF Conference on Computer Vision and Pattern Recognition}, pages 4927--4936, 2023.

\bibitem[Yang et~al.(2023)Yang, Chen, Wang, Manivasagam, Ma, Yang, and Urtasun]{yang2023unisim}
Ze Yang, Yun Chen, Jingkang Wang, Sivabalan Manivasagam, Wei-Chiu Ma, Anqi~Joyce Yang, and Raquel Urtasun.
\newblock Unisim: A neural closed-loop sensor simulator.
\newblock In \emph{2023 IEEE/CVF Conference on Computer Vision and Pattern Recognition (CVPR)}, pages 1389--1399. IEEE, 2023.

\bibitem[Yarats et~al.()Yarats, Kostrikov, and Fergus]{yarats2021image}
Denis Yarats, Ilya Kostrikov, and Rob Fergus.
\newblock Image augmentation is all you need: Regularizing deep reinforcement learning from pixels.
\newblock In \emph{International conference on learning representations}.

\bibitem[Yu et~al.()Yu, Foote, Mooney, and Mart{\'\i}n-Mart{\'\i}n]{language_sim2real}
Albert Yu, Adeline Foote, Ray Mooney, and Roberto Mart{\'\i}n-Mart{\'\i}n.
\newblock Natural language can help bridge the sim2real gap.
\newblock In \emph{RSS 2024 Workshop: Data Generation for Robotics}.

\end{thebibliography}
}

\clearpage
\begin{bibunit}[ieeenat_fullname]
\setcounter{page}{1}
\maketitlesupplementary

\section{Source Environment Details}
\label{sec: env details}

\subsection{Generating ProcTHOR-100K-Hard}
The abstract source environments were procedurally generated house layouts using ProcTHOR's heuristics \cite{deitkeprocthor}. Each generated layout specifies room polygons, walls, doors and object poses. We project these onto a 2D floor plan at the beginning of an episode.

\cref{tab:procthor_generation} lists the generation settings. To increase clutter and layout diversity, we reduced the average room size, increased the number of rooms per house, randomly moved objects from corners to rooms centers, and perturbed the orientation of selected furniture. We generated 100,000 houses for training.

\begin{table}[h]
\centering\small\setlength{\tabcolsep}{3pt}
\begin{tabular}{@{}lrr@{}}
\toprule
ProcTHOR & 10K (official) & 100K-Hard \\
\midrule
\# Training houses & 10,000 & 100,000 \\
Interior boundary scale (m) & $[1.6,2.2]$ & $[1.3,1.5]$ \\
Room count & 1--8, 10 & 4--8, 10 \\
Corners redirected to interior & 0\% & 20\% \\
Chair, armchair yaw perturbation & none added & $\pm20^\circ$ \\
Sofa, dining table yaw perturbation & none added & $\pm10^\circ$ \\
Decorative copies per type per surface & 3 & 1 \\
\bottomrule
\end{tabular}
\caption{ProcTHOR generation settings.}
\label{tab:procthor_generation}
\vspace{-10pt}
\end{table}

\subsection{Observations}

Each house is represented with a single RGB image of the 2D floor plan. We first rasterize room polygons and walls on a $500\times500$ pixel canvas. Doors are represented as openings on room boundaries. Objects taller than 0.30 m are projected as obstacles. 

\begin{figure}[t]
  \centering
   \includegraphics[width=\linewidth]{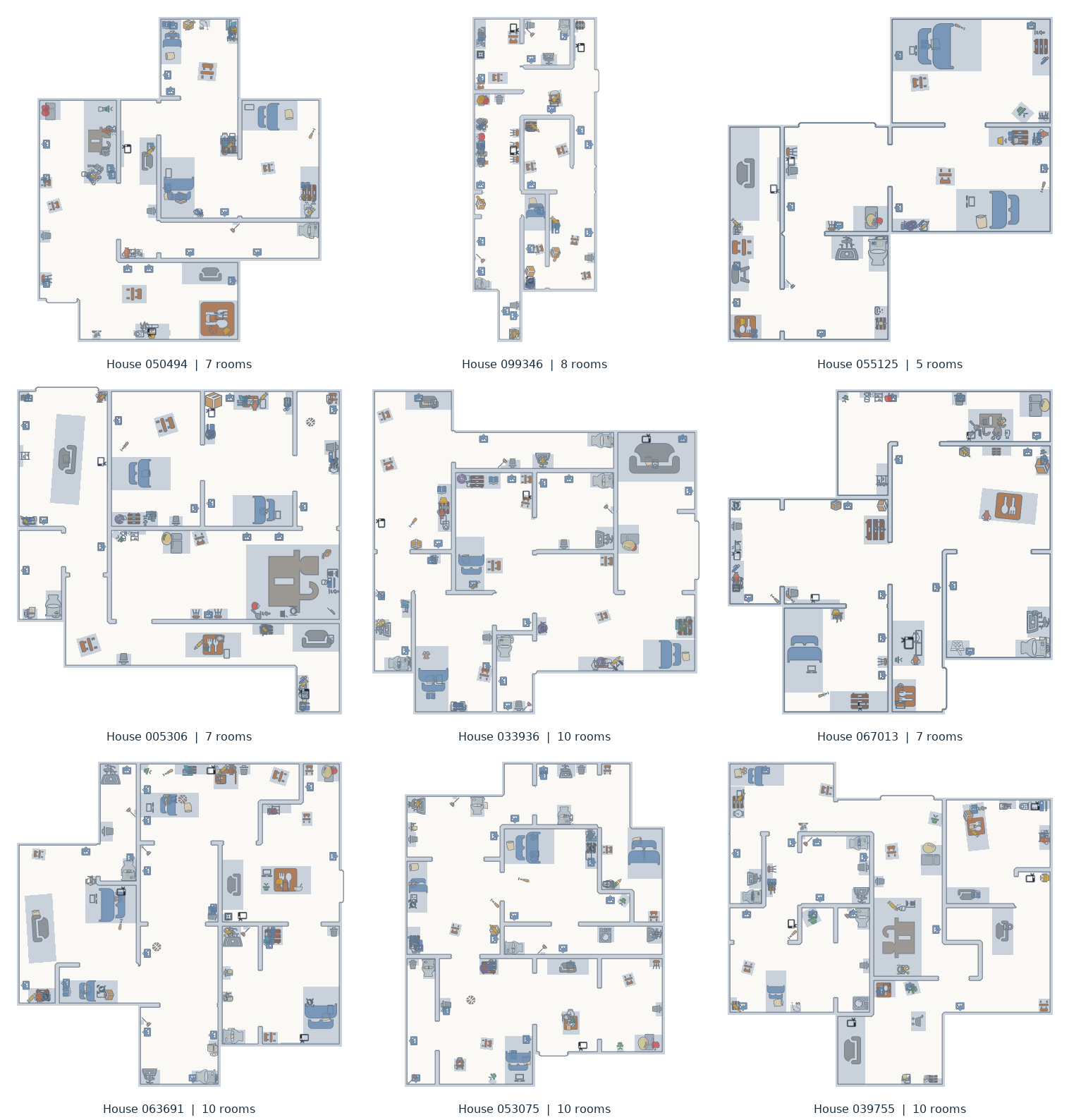}
   \caption{\textbf{Example 100K-Hard houses.}}
   \label{fig: example_procthor}
\end{figure}

For PointNav, only traversability geometry is rendered, while ObjectNav renders object symbols (\cref{fig: envs_preview}) based on their sampled poses. \cref{fig: example_procthor} shows example houses. 

To construct each observation, we crop a $5\,\mathrm{m}\times5\,\mathrm{m}$ region directly ahead of the agent, aligned with its heading. We compute the visibility mask by casting rays against walls and restricting the field of view (FOV) to match Habitat. ObjectNav uses a horizontal FOV of $63.5^\circ$, matching the center crop of Habitat's $79^\circ$, $640\times480$ camera. PointNav uses $90^\circ$. We resize each observation to $256\times256$ pixels.

\subsection{Episode sampling}
PointNav samples a reachable coordinate as goal. ObjectNav samples uniformly among the six goal categories present in a house. Following Habitat's viewpoint-based goal region definition, we define the success region as navigable points within a certain distance of and has a line of sight to the target object. We set this distance to  0.60 m to be conservative. Both PointNav and ObjectNav requires initialization points to be at least 1.0 m from the goal, with uniform initial heading.

Following Habitat, both tasks use forward, left, right, and STOP, with 0.25\,m forward motion and a 500-step budget. PointNav uses $10^\circ$ turns, a 0.10 m robot radius, and allows sliding on collision. ObjectNav uses $30^\circ$ turns, a 0.18 m robot radius, and disables sliding.

\section{Representation Alignment Details}
\label{sec: alignment_details}

\subsection{Paired Data Collection}
We collect observations in the target environment (Habitat) using the unaligned policy trained in the source environment. To prevent the agent from getting stuck, we reset the episode after five accumulated collision steps. We render the abstract counterpart of each target observation using the recorded agent and object poses and Habitat's top-down navigability map.

HM3D includes over a thousand annotated object categories. When a category name does not exactly match a ProcTHOR category for which we have a symbol, we ask a language model to select the closest match or leave the category unmapped (\eg ``refrigerator'' maps to ``fridge''). We omit structural and unlabeled HM3D categories and hold out pairs from two distinct scenes for validation.

\subsection{Cross-Fidelity Observation Retrieval}

\begin{figure}[h]
  \centering
   \includegraphics[width=\linewidth]{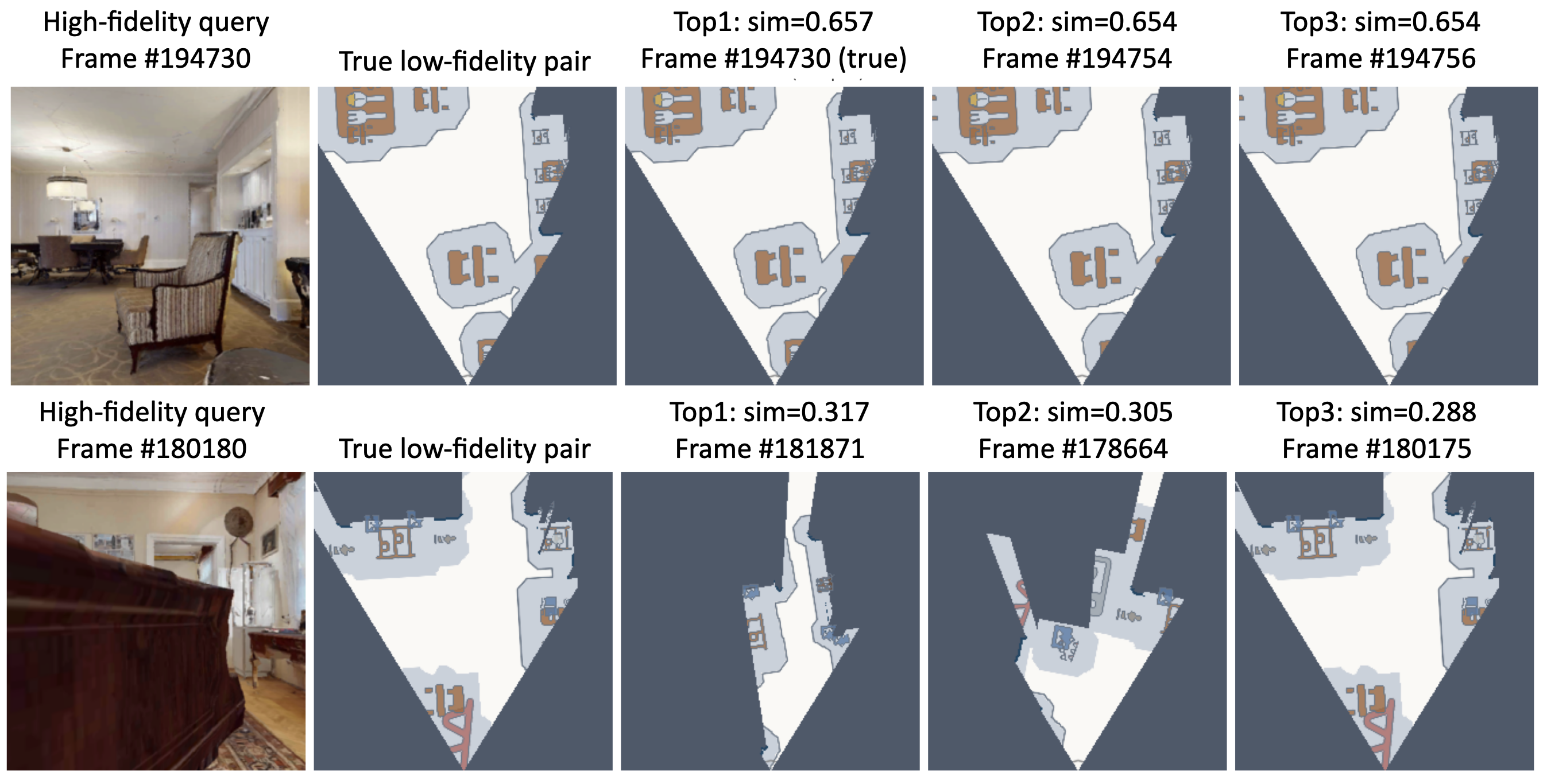}
   \caption{\textbf{Examples of High-Low fidelity Observation Retrieval in Aligned Space.}}
   \label{fig: example_retrieval}
\end{figure}

\begin{figure}[h]
  \centering
   \includegraphics[width=\linewidth]{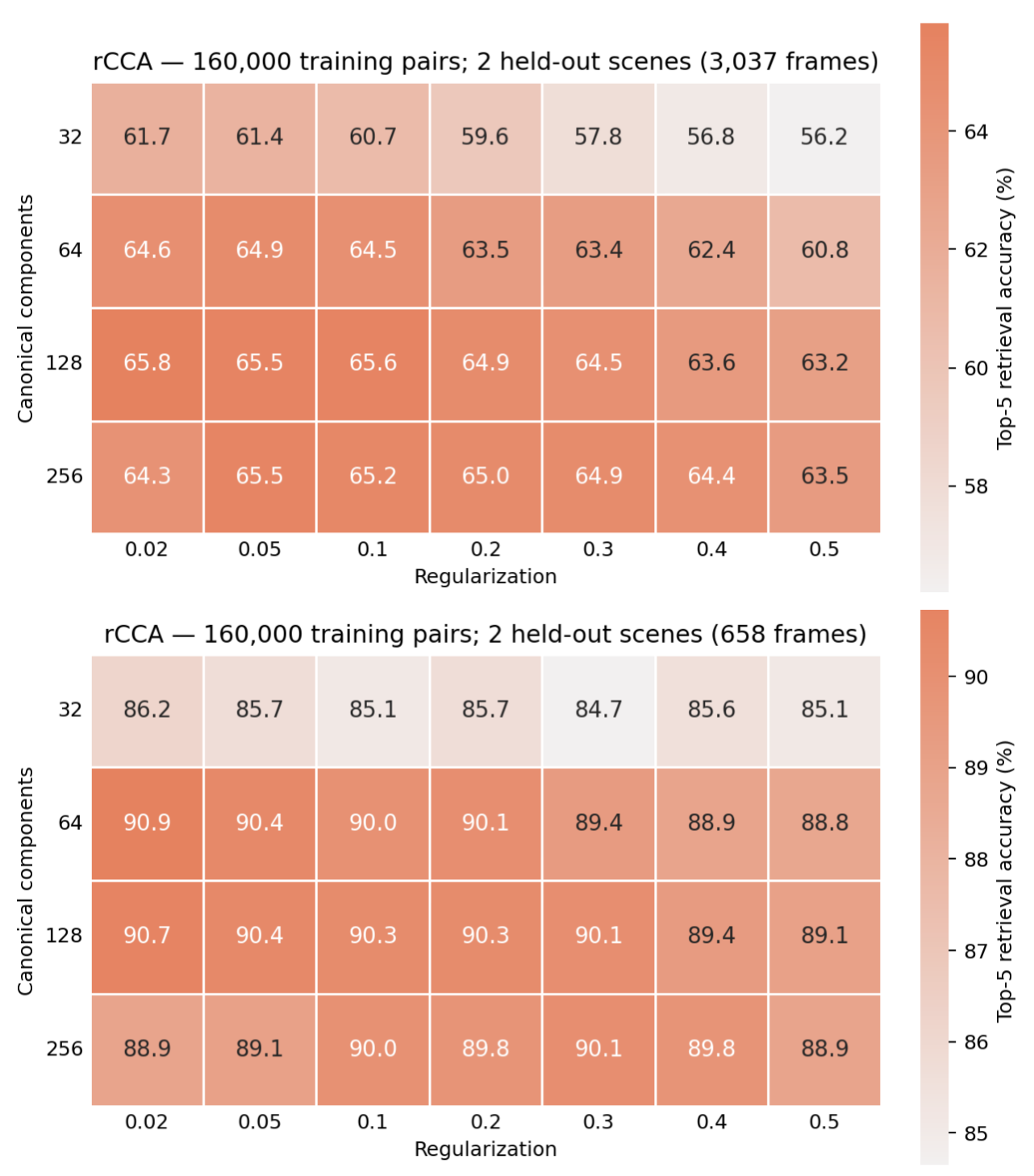}
   \caption{\textbf{Top-5 retrieval accuracy across CCA component counts and regularization strengths.}}
   \label{fig: heatmap}
\end{figure}

Within the held-out pairs, we use the Top-5 retrieval accuracy of high-low fidelity pairs as indicator of alignment quality of a pair of projectors. We swept number of CCA components $C\in\{32,64,128,256\}$ and regularization strength $r\in\{0.02,0.05,0.1,0.2,0.3,0.4,0.5\}$. We select a fixed $C=128$ as a controlled shared representation dimension as it performs most robustly across configurations. Example retrievals are shown in \cref{fig: example_retrieval}. Parameter sweep results are shown in \cref{fig: heatmap}.

\subsection{Alignment Baselines}
Our method and all alignment baselines use DINOv3-B to encode observations, then apply PCA separately in each domain to reduce the features to 1,024 dimensions. Below, \emph{features} refers to these PCA features.

\emph{Relative Representations.} Each pair of high- and low-fidelity features form one ``anchor'' per domain. We represent an observation by its cosine similarities to all anchors in its own domain, so 5,000 pairs yield a 5,000-dimensional representation. A learned $5000\rightarrow128$ layer projects this representation before it enters the policy head. We train the policy in the low-fidelity environment using low-fidelity relative representations and deploy it in Habitat using high-fidelity relative representations, without updating its weights. We evaluate our method with 5,000 pairs for this comparison.

\emph{Regression.} We use ridge regression to learn a linear mapping $W$ from target features $X_t$ to source features $X_s$ by minimizing $\lVert X_tW-X_s\rVert_F^2/n+\lambda\lVert W\rVert_F^2$, where $n$ is the number of pairs. We use held-out pairs to select the regularization strength $\lambda\in\{0,0.02,0.05,0.1,0.2,0.3,0.4,0.5\}$. At zero regularization, the objective reduces to ordinary least squares. We train the policy head on low-fidelity features. At deployment, we apply $W$ to target features and pass the predicted source features to the policy head.

\emph{Procrustes} minimizes $\lVert X_tQ-X_s\rVert_F^2$ over orthogonal $Q$, with other settings identical to \emph{Regression}.

\subsection{Source Environment Context Ablation Details}
\begin{figure}[h]
  \centering
   \includegraphics[width=\linewidth]{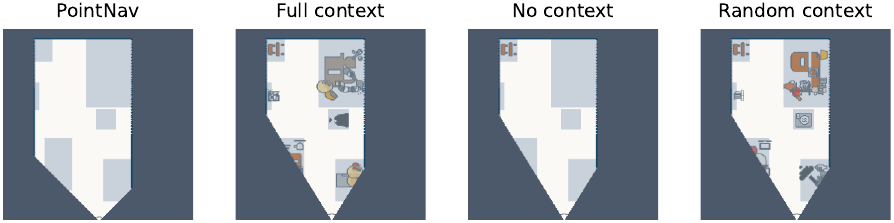}
   \caption{\textbf{Examples of rendering versions for PointNav, Full Context ObjectNav, No Context and Random Context.}}
   \label{fig: context}
\end{figure}

We discussed how source environment object context contributed to transfer in \cref{sec:analysis}. \cref{fig: context} shows examples of rendering versions for PointNav, Full Context ObjectNav, No Context and Random Context.

\section{Training and Evaluation Details}
\label{sec: training details}

\subsection{Policy training details}
A linear layer with ReLU maps the 128-dimensional features to 512 dimensions. We then concatenate it with the task-sensor and previous-action embeddings and pass it to a two-layer, 512-unit LSTM. The LSTM output feeds a categorical action head and a scalar value head. We train the policy with PPO and Variable Experience Rollouts (VER). \cref{tab:ver_hyperparams} lists the training hyperparameters.

\begin{table}[h]
    \centering
    \caption{Hyperparameters for VER training.}
    \label{tab:ver_hyperparams}
    \begin{tabular}{lc}
        \toprule
        \textbf{Hyperparameter} & \textbf{Value} \\
        \midrule
        Total timesteps (ObjectNav/PointNav)          & 400M/100M \\
        Learning rate            & $2.5 \times 10^{-4}$ \\
        GPUs                     & 8 \\
        Environments per GPU     & $16$ \\
        Rollout steps            & $128$ \\
        Learning rate annealing  & False \\
        Discount factor ($\gamma$) & $0.99$ \\
        GAE lambda ($\lambda$)   & $0.95$ \\
        Number of minibatches    & $2$ \\
        PPO epochs               & $3$ \\
        Advantage normalization  & False \\
        PPO clipping coefficient & $0.2$ \\
        Value loss clipping      & True \\
        Entropy coefficient      & $0.01$ \\
        Value loss coefficient   & $0.5$ \\
        Maximum gradient norm    & $0.2$ \\
        Inference workers per GPU& $2$ \\
        \bottomrule
    \end{tabular}
    \vspace{-10pt}
\end{table}

\subsection{Evaluation details}
We evaluate on 2,500 HM3Dv1 PointNav, 2,000 HM3Dv1 ObjectNav, and 1,000 HM3Dv2 ObjectNav validation episodes per seed. Each evaluation samples actions from the fixed policy. As LightNav~\cite{wang2026lightnav} notes, Habitat-Sim's default vertical navmesh cell size of 0.20\,m is incompatible for the 0.10\,m viewpoint success threshold on HM3Dv2 ObjectNav. Following their approach, we set the vertical cell size to 0.05\,m (\url{https://github.com/lightorigins/LightNav-0/blob/main/docs/EVAL_HABITAT.md#navmesh-alignment-hm3d-objectnav-v2}).

For reporting results, we first average episodes within each evaluation seed, then report the mean and population standard deviation across seeds 0, 1, and 2.

\section{Additional Results}

\subsection{Comparison to Target Environment Training} 
We compare the amount of target-domain (Habitat) data required of our transfer method and direct training on the HM3Dv2 ObjectNav training split. Both methods use the same RL hyperparameters and observation and action spaces. To reach 49\% validation SR, direct training required 25.8M target observations, while our method used 5,000 target observations for alignment. At 58\% SR, the corresponding counts were 73M and 160,000. Direct training peaked at 60.4\% SR within 400M steps, 2.2\% above our best transfer result. These results suggest that training in diverse low-fidelity environments can reach similar performance of direct target training, while using roughly 400 to 5,000 times fewer target observations.

\subsection{VFM Feature Processing} 
\label{appendix: feature_process}

We compared global average pooling, the CLS token, and flattened spatial features for DINOv3-B (\cref{tab:features}). Flattening process is the described in \cref{subsec: exp_navigation}. Flattened features achieved the highest SR (58.0\%) and SPL (26.9\%), outperforming CLS tokens (47.3\% SR) and global pooling (38.9\% SR). These results indicated that preserving spatial information in VFM features was important for cross-fidelity navigation transfer.

\begin{table}[h!]
    \centering
    \small
    \caption{\textbf{VFM feature processing.} ObjectNav transfer with different DINOv3-B feature processing. }
    \label{tab:features}
    \begin{tabular}{@{}lcc@{}}
        \toprule
        Representation & SR (\%) & SPL (\%) \\
        \midrule
        Pool & $38.9\pm0.5$ & $14.6\pm0.0$ \\
        CLS & $47.3\pm1.7$ & $19.8\pm0.7$ \\
        Flatten & $\mathbf{58.0\pm0.6}$ & $\mathbf{26.9\pm0.0}$ \\
        \bottomrule
    \end{tabular}
\end{table}

\subsection{Policy Training Curves}
\begin{figure}[h]
  \centering
   \includegraphics[width=\linewidth]{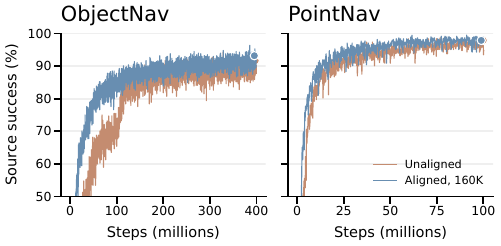}
   \caption{\textbf{Policy training curves in the source environment.}}
   \label{fig:learning_curves}
\end{figure}

Source learning curves of policy training with and without representation alignment are shown in \cref{fig:learning_curves}. Training in aligned space led to faster convergence. We hypothesize that this is because through alignment, the shared CCA space exposes more structured task-relevant variables.

\subsection{Number of pairs}
Table~\ref{tab:supp-budget} gives the results of the data-scaling experiment in \cref{sec:analysis}. For each nonzero budget, we fit the CCA alignment and train a separate policy in the source environment. Top-5 retrieval accuracy and transfer SR increases with the number of pairs. SR is comparable at 80K and 160K pairs, while the larger budget improves path efficiency.

\begin{table}[ht]
\centering\small\setlength{\tabcolsep}{5pt}
\begin{tabular}{@{}rrrr@{}}
\toprule
Pairs & Top-5 (\%) & SR (\%) & SPL (\%) \\
\midrule
0 & --- & $0.60\pm0.22$ & $0.18\pm0.09$ \\
2K & 41.36 & $36.80\pm0.54$ & $13.58\pm0.23$ \\
5K & 52.12 & $49.23\pm0.78$ & $19.69\pm0.52$ \\
10K & 57.75 & $50.37\pm1.31$ & $20.57\pm0.65$ \\
20K & 62.53 & $49.70\pm0.29$ & $22.82\pm0.08$ \\
40K & 63.88 & $53.90\pm0.71$ & $22.69\pm0.31$ \\
80K & 65.49 & $\mathbf{58.20\pm0.99}$ & $25.15\pm0.52$ \\
160K & \textbf{65.82} & $57.97\pm0.60$ & $\mathbf{26.85\pm0.03}$ \\
\bottomrule
\end{tabular}
\caption{HM3Dv2 ObjectNav at each alignment budget. Zero pairs denotes direct transfer of source-trained policy without alignment.}
\label{tab:supp-budget}
\end{table}

\subsection{Failure Modes}
\begin{figure}[h]
  \centering
   \includegraphics[width=0.8\linewidth]{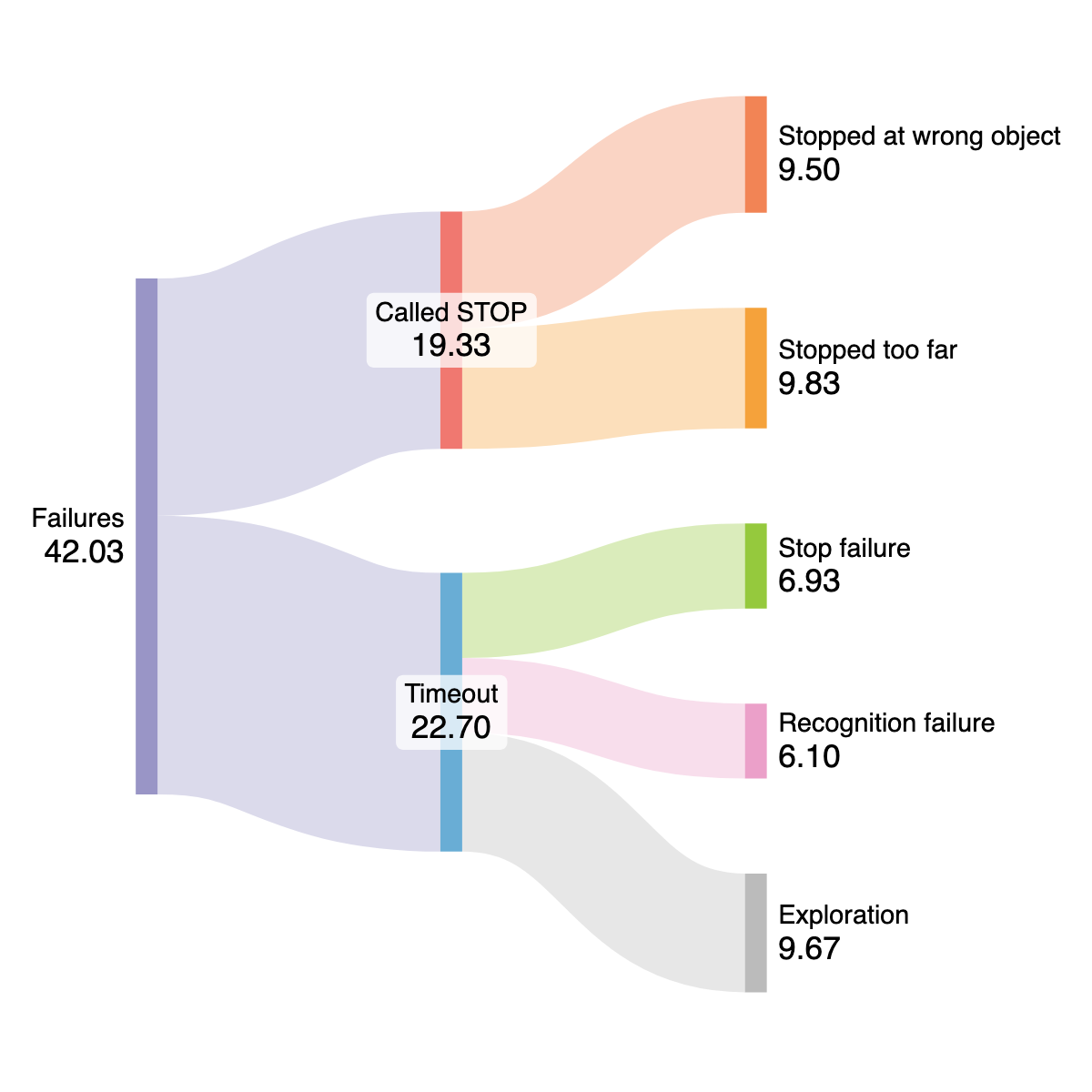}
   \caption{\textbf{Failure cases breakdown.} }
   \label{fig: failure}
\end{figure}

\cref{fig: failure} shows the failure modes of the 160K ObjectNav policy. Averaged across three seeds, the agent saw the goal in 80.57\% of validation episodes, reached a valid viewpoint in 70.13\%, and succeeded in 57.97\%. The agent used up the 500 step budget without seeing the target in 9.67\% of all episodes. In another 6.10\%, it saw the target but timed out before reaching a valid viewpoint. In 6.93\%, it reached a valid viewpoint but never called STOP. The agent saw the target but stopped outside the valid region in 9.83\% of episodes, and called STOP without seeing the correct object in 9.50\%.

These results suggest three directions for improvement. Stronger VFMs may improve target-domain object recognition through better alignment. More precise viewpoint annotations in the source environment may improve stopping decisions. More diverse and challenging source layouts and episodes may improve exploration effectiveness.

{\small
    \putbib[supp]
}
\end{bibunit}

\end{document}